\documentclass[11pt]{article}
\usepackage{booktabs,multirow,array}
\usepackage[table]{xcolor}
\usepackage[normalem]{ulem}

\definecolor{oursbg}{HTML}{EBF1F9}
\definecolor{groupbg}{HTML}{EBF0FB}
\definecolor{refgray}{HTML}{4A5568}
\definecolor{gaincolor}{HTML}{285624}
\colorlet{wincol}{gaincolor}
\definecolor{dropcolor}{HTML}{8D312D}
\colorlet{mutecol}{refgray}
\definecolor{algkw}{HTML}{344970}
\colorlet{algstage}{groupbg}
\colorlet{algcm}{refgray}
\definecolor{algrule}{HTML}{93A7D4}

\newcommand{\tabcite}[1]{\textnormal{\scriptsize\citep{#1}}}
\DeclareRobustCommand{\methodlink}[2]{\hyperlink{cite.#1}{\textcolor{black}{#2}}}
\newcommand{\policycite}[2]{\methodlink{#1}{#2}~\mbox{\tabcite{#1}}}
\newcommand{\policyhead}[2]{\begin{tabular}{@{}c@{}}\tabhead{\methodlink{#1}{#2}}\\\tabcite{#1}\end{tabular}}
\newcommand{\tabGRPO}{\policycite{grpo}{GRPO}}
\newcommand{\tabDAPO}{\policycite{dapo}{DAPO}}
\newcommand{\tabMRT}{\policycite{mrt}{MRT}}
\newcommand{\tabVinePPO}{\policycite{vine}{VinePPO}}
\newcommand{\tabSCoRe}{\policycite{score}{SCoRe}}
\newcommand{\tabCCOPD}{\tabcite{ccopd}}

\newcommand{\tabletitle}[1]{\textbf{#1}}

\newcommand{\best}[1]{\textbf{\boldmath #1}}
\newcommand{\second}[1]{\uline{#1}}

\newcommand{\tabhead}[1]{\textcolor{algkw}{\textbf{\boldmath #1}}}

\newcommand{\metricup}[1]{#1\,$\uparrow$}
\newcommand{\metricdown}[1]{#1\,$\downarrow$}
\newcommand{\uphead}[1]{\metricup{\tabhead{#1}}}
\newcommand{\downhead}[1]{\metricdown{\tabhead{#1}}}
\renewcommand{\toprule}{\specialrule{\heavyrulewidth}{\abovetopsep}{\dimexpr\belowrulesep-.05pt\relax}}
\renewcommand{\midrule}{\specialrule{\lightrulewidth}{\aboverulesep}{\dimexpr\belowrulesep+.05pt\relax}}
\renewcommand{\bottomrule}{\specialrule{\heavyrulewidth}{\aboverulesep}{\dimexpr\belowbottomsep-.05pt\relax}}
\newcommand{\oursrow}{\rowcolor{oursbg}}
\newcommand{\methodrow}{\oursrow\cellcolor{white}}
\newcommand{\modelcell}[3]{\multirow{-#1}{*}{\shortstack[c]{\tabhead{#2}\\\tabcite{#3}}}}
\newcommand{\missing}{\textemdash}
\newcommand{\ourscell}[1]{\cellcolor{oursbg}#1}
\newcommand{\oursname}[1]{\textcolor{algkw}{\textbf{#1}}}
\definecolor{tablegroup}{HTML}{F4F6F8}
\newcommand{\grouprow}[2]{\rowcolor{tablegroup}\multicolumn{#1}{l}{\textit{#2}}}

\NewDocumentCommand{\gain}{s m}{\textcolor{gaincolor}{\IfBooleanTF{#1}{#2}{{\scriptsize\,(#2)}}}}
\NewDocumentCommand{\drop}{s m}{\textcolor{dropcolor}{\IfBooleanTF{#1}{#2}{{\scriptsize\,(#2)}}}}
\newcommand{\std}[1]{{\scriptsize\textcolor{refgray}{\,$\pm$#1}}}

\newcommand{\tabsetup}{%
  \small
  \renewcommand{\arraystretch}{1.12}%
  \setlength{\tabcolsep}{4.5pt}%
  \setlength{\aboverulesep}{0pt}%
  \setlength{\belowrulesep}{0pt}%
  \setlength{\extrarowheight}{1.6pt}%
}
\newcommand{\tabspace}[1]{\setlength{\tabcolsep}{#1}}
\newcommand{\tabcompact}[1]{\footnotesize\tabspace{#1}}

\newcommand{\paneltitle}[2]{%
  \begingroup\setlength{\fboxsep}{0pt}\fontsize{7.8}{10}\selectfont\bfseries
  \noindent\colorbox{algkw}{\makebox[.25\linewidth]{\rule[-4pt]{0pt}{14pt}\textcolor{white}{#1}}}%
  \colorbox{algstage}{\makebox[.75\linewidth][l]{\rule[-4pt]{0pt}{14pt}\hspace{3pt}\textcolor{algkw}{#2}}}%
  \par\endgroup
}
\newcommand{\algln}[1]{\makebox[1.35em][r]{\textcolor{algcm}{\scriptsize #1}}\hspace{0.6em}}
\newcommand{\algkw}[1]{\textbf{\textcolor{algkw}{#1}}}
\newcommand{\algcm}[1]{\hfill{\scriptsize\textcolor{algcm}{$\triangleright$ #1}}}
\newcommand{\promptvar}[1]{\textcolor{algkw}{\ttfamily\bfseries #1}}
\newcommand{\promptrole}[1]{\textbf{\textcolor{algkw}{#1}}}
\newenvironment{prompttable}[2]{%
  \par\vspace{3pt}\noindent\begin{minipage}{\linewidth}%
  {\hypersetup{linkcolor=white}\paneltitle{#1}{#2}}%
  \begingroup
  \fontsize{8}{9}\selectfont
  \renewcommand{\arraystretch}{1.15}%
  \setlength{\tabcolsep}{3pt}%
  \setlength{\aboverulesep}{0pt}\setlength{\belowrulesep}{0pt}%
  \noindent\begin{tabular}{%
    >{\columncolor{groupbg}\raggedright\arraybackslash\scriptsize\bfseries}p{\dimexpr.25\linewidth-2\tabcolsep\relax}%
    >{\raggedright\arraybackslash}p{\dimexpr.75\linewidth-2\tabcolsep\relax}}%
}{%
  \end{tabular}\par
  \endgroup
  {\color{algkw}\hrule height .6pt}%
  \end{minipage}%
  \par\vspace{4pt}%
}

\usepackage[preprint]{acl}
\makeatletter
\@ifundefined{IfHookEmptyTF}{}{\IfHookEmptyTF{build/column/before}{}{%
  \RemoveFromHook{build/column/before}[lineno]%
  \let\mpo@saved@LN@makecol\@LN@makecol%
  \AtBeginDocument{\let\@LN@makecol\mpo@saved@LN@makecol}%
}}
\makeatother
\usepackage{times,latexsym}
\usepackage[T1]{fontenc}
\usepackage[utf8]{inputenc}
\usepackage{microtype,graphicx,amsmath,amssymb,stfloats}
\newcommand{\sg}{\operatorname{sg}}
\newcommand{\KL}{D_{\mathrm{KL}}}

\renewcommand{\topfraction}{0.92}
\renewcommand{\bottomfraction}{0.85}
\renewcommand{\textfraction}{0.08}
\renewcommand{\floatpagefraction}{0.80}
\renewcommand{\dbltopfraction}{0.90}
\renewcommand{\dblfloatpagefraction}{0.80}
\title{When a Wrong Draft Lingers:\\Markov-Consistent Policy Optimization for LLM Reasoning}
\author{Xiang Chen$^{1,3}$, Shengzhi Wang$^1$, Futao Su$^{2,3}$ \\
\textbf{Mingqing Liu$^1$, Wen Fang$^1$, Mingliang Xiong$^1$, Qingwen Liu$^{1,*}$} \\[3pt]
$^1$Tongji University \quad $^2$Shanghai Jiao Tong University \quad $^3$Xiaohongshu \\[2pt] {\small $^{*}$Corresponding author.}}
\begin{document}
\maketitle

\begin{abstract}
Reinforcement learning (RL) has substantially improved the multi-step reasoning capabilities of large language models (LLMs). However, in multi-turn or cached workflows, an earlier failed attempt often lingers in context during retries, misleading reasoning even from a valid partial solution. To make reasoning depend only on the current valid state rather than discarded history, we propose Markov-Consistent Policy Optimization (MPO). Instead of external teachers, MPO reverses self-distillation: the policy's own draft-free view acts as an online teacher, using forward KL alongside GRPO to remove drift caused by failed drafts. During training, it also practices draft-free retries to keep this teacher reliable, while inference remains a single pass. To isolate this interference from prompt length, we also introduce \textsc{OOD-History-Triplet} (825 math problems), pairing valid starting steps with no draft, an unrelated draft, or a same-problem wrong draft. On this benchmark, standard GRPO drops 6.86--17.18 percentage points (pp) from unrelated drafts to same-problem failures. In contrast, MPO lifts recovery by 4.48--17.33~pp over GRPO across three backbones while matching or slightly improving single-turn math. Without retraining, MPO also transfers to cross-agent handoffs (+17.44~pp) and out-of-domain GPQA-Diamond (+5.18--9.03~pp).
\end{abstract}

\section{Introduction}
\begin{figure}[t]
\centering
{\footnotesize\textbf{(a) Same working state, different histories}}\par\vspace{1.5pt}
\includegraphics[width=\columnwidth]{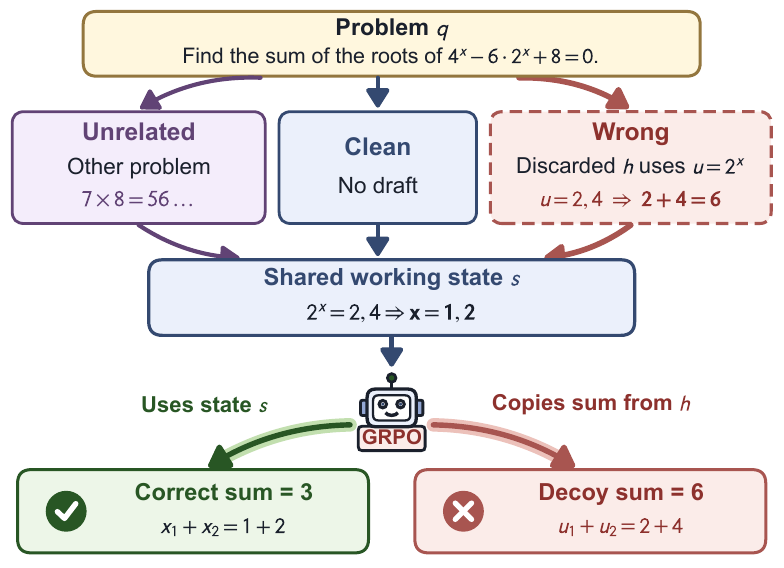}\par\vspace{6pt}
{\footnotesize\textbf{(b) GRPO accuracy and the gap $G_{\mathrm{sem}}=U-W$}}\par\vspace{1.5pt}
\includegraphics[width=\columnwidth]{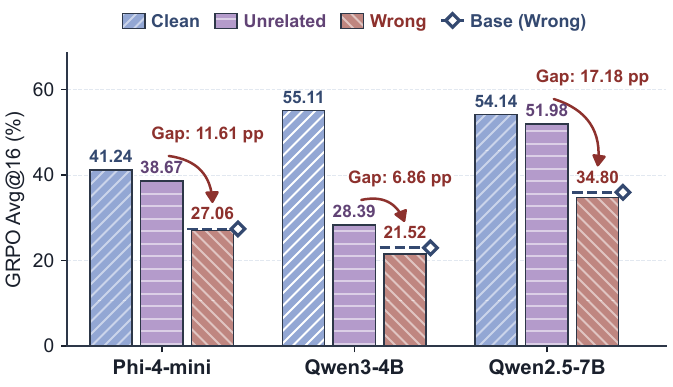}
\caption{\tabletitle{A discarded error at a fixed working state.} \textbf{(a)} Illustrative example. \textbf{(b)} GRPO accuracy on 825 triplets (Table~\ref{tab:main}); matched gap $G_{\mathrm{sem}}{=}U{-}W$ subtracts Wrong ($W$) from Unrelated ($U$).}
\label{fig:motivation}
\end{figure}
Reinforcement learning with verifiable rewards (RLVR) has markedly advanced reasoning in large language models (LLMs) \citep{deepseekr1,dapo}. In multi-turn agent transcripts and key--value prefix-cached serving \citep{vllm}, however, discarded attempts often remain verbatim beside a corrected state, letting prior errors persist \citep{lost,contextualdrag}. We call this context \emph{dirty}. In this setting, can an RLVR-trained model ignore a discarded draft that remains visible to self-attention?

Figure~\ref{fig:motivation}a shows how a discarded draft can sway the answer. Asked for the root sum of $4^x-6\cdot 2^x+8=0$, a solver sets $u=2^x$, finds $u=2,4$, and outputs $6$. A reviewer marks that draft obsolete and gives the state $x=1,2$; although this suffices for $x_1+x_2=3$, the dirty context can still mislead the solver into outputting $6$.

Beyond generic distraction from unrelated text \citep{gsmdc}, a same-problem failure injects a plausible decoy answer and path, compounding self-correction blind spots \citep{tsui2026selfcorrection}. To isolate it, we build \textsc{OOD-History-Triplet}: 825 math problems fixing the working state across \emph{Clean} (no draft), \emph{Unrelated} ($U$, another problem's draft), and \emph{Wrong} ($W$, a length-matched same-problem failure; Figure~\ref{fig:motivation}a). The matched gap $G_{\mathrm{sem}}{=}U{-}W$ measures the extra accuracy drop from same-problem interference at equal draft length. In Figure~\ref{fig:motivation}b, $G_{\mathrm{sem}}$ reaches $8.09$--$15.86$ percentage points (pp) on base models (Base) and $6.86$--$17.18$~pp after Group Relative Policy Optimization (GRPO) \citep{grpo} (51.98\% to 34.80\% on Qwen2.5-7B), with GRPO trailing Base on Wrong (diamonds).

Existing RL baselines supervise answers \citep{grpo,dapo}, multi-turn revisions \citep{score}, or step credit \citep{mrt,vine} (Table~\ref{tab:related}). Although process studies locate errors \citep{zheng2025processbench}, trajectory rewards do not constrain where an obsolete draft warps next-token predictions. Once the solver reaches $x=1,2$ (Figure~\ref{fig:motivation}a), that draft should not alter its continuation; we call history invariance at a sufficient state \emph{conditional Markov consistency}.

\begin{figure*}[!t]
\centering
\includegraphics[width=\textwidth]{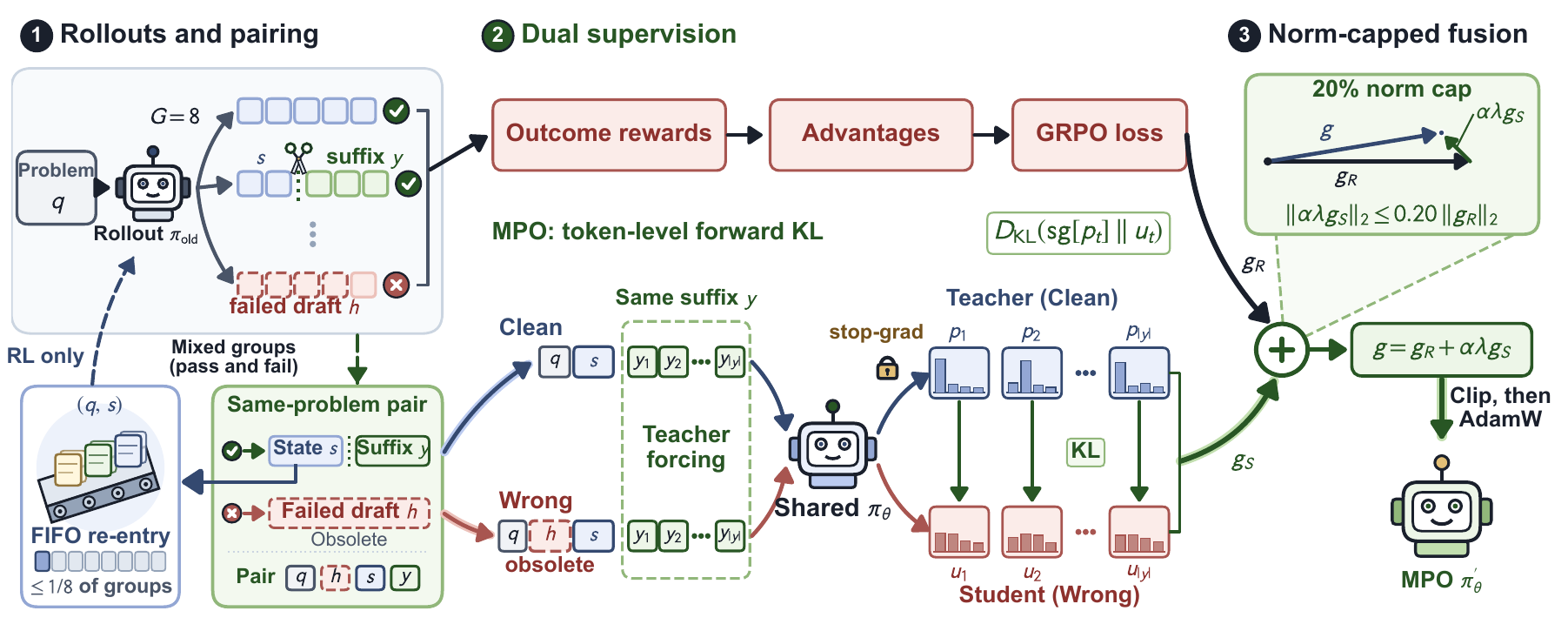}
\caption{\tabletitle{MPO training on Qwen.} Clean (teacher, top row) and Wrong (student, bottom row) replay the same suffix $y$; token-level forward KL aligns each $u_t$ to $\mathrm{sg}[p_t]$ (Eq.~\eqref{eq:screen}) alongside clipped GRPO and norm-capped fusion.}
\label{fig:method}
\end{figure*}

To enforce it, we propose \textbf{Markov-Consistent Policy Optimization (MPO)} (Figure~\ref{fig:method}). Unlike distillation with external solutions or frozen teachers \citep{distill,ccopd} (Table~\ref{tab:related}), MPO pairs passing continuations with same-problem failures, using token-level forward Kullback--Leibler (KL) divergence to align failure-visible predictions to the policy's draft-free distribution alongside GRPO. In parallel, \emph{clean re-entry} practices draft-free resumption so this clean teacher stays reliable. Together, these components substantially improve recovery from lingering errors without sacrificing single-turn math accuracy. Our main contributions are threefold:

\begin{itemize}
\item \textbf{A matched test of draft interference.} We introduce \textsc{OOD-History-Triplet} (825 length-matched triplets), exposing a 6.86--17.18~pp GRPO drop from Unrelated to Wrong (Sections~\ref{sec:motivation} and~\ref{sec:main_results}).
\item \textbf{Markov-consistent training for recovery.} Across three backbones, MPO lifts Wrong accuracy by 4.48--17.33~pp and cuts $G_{\mathrm{sem}}$ by 4.08--14.83~pp over GRPO at similar single-turn math scores. Three-seed Qwen3-4B ablations show same-problem pairing ($+11.20$~pp) and KL with clean re-entry ($+6.51$~pp at equal budgets) drive these gains (Sections~\ref{sec:main_results}--\ref{sec:ablation}).
\item \textbf{Zero-shot transfer across agents and domains.} Without further training, MPO lifts Qwen3-4B in cross-agent handoffs on 225 Phi-4-mini GRPO failures from 19.83\% to 37.28\% ($+17.44$~pp), and beats GRPO by 5.18--9.03~pp on GPQA-Diamond with external failures across two Qwen models (Section~\ref{sec:deployment}).
\end{itemize}

\section{Related Work}%
\label{sec:related}
\begin{table}[!t]
\centering
\tabsetup\scriptsize\tabspace{2pt}
\resizebox{\columnwidth}{!}{%
\begin{tabular}{@{}llll@{}}
\toprule
\tabhead{Method} & \tabhead{Context} & \tabhead{Signal} & \tabhead{Teacher} \\
\midrule
\methodlink{grpo}{GRPO} / \methodlink{dapo}{DAPO} & Sampled answers & Answer RL & \missing \\
\methodlink{score}{SCoRe} & Earlier attempt & Revision RL & \missing \\
\methodlink{mrt}{MRT} / \methodlink{vine}{VinePPO} & Intermediate steps & Step credit & \missing \\
\methodlink{yuan}{Markov states} & Logic puzzles & State estimation & \missing \\
\midrule
\methodlink{mopd}{MOPD} & Multiple rollouts & Distillation & Peer outcomes \\
\methodlink{ccopd}{CCOPD} & Multi-turn & Distillation & Full (frozen) \\
\oursrow \oursname{MPO (Ours)} & Marked failure & KL + GRPO & Clean (online) \\
\bottomrule
\end{tabular}}
\caption{\tabletitle{How methods use prior context.} Dashes mark details outside this comparison.}
\label{tab:related}
\end{table}

\paragraph{Why lingering drafts hurt recovery.}
When old text stays in context, two weaknesses appear: irrelevant text distracts LLMs \citep{shi,gsmdc}, and earlier errors persist across turns and retries \citep{lost,contextualdrag}. This reflects self-correction blind spots \citep{huang2024selfcorrect,tsui2026selfcorrection}, weak step-error localization \citep{kamoi2024selfcorrect,zheng2025processbench}, and feedback friction \citep{friction}, yet prior work rarely fixes a valid state to isolate same-problem errors.

\paragraph{Why RL alone does not remove interference.}
Can RL teach models to ignore lingering drafts? Table~\ref{tab:related} compares prior RL: GRPO and DAPO (decoupled clipping with dynamic sampling) reward answers \citep{grpo,dapo}, RISE and SCoRe (self-correction via RL) revise earlier attempts \citep{qu2024rise,score}, and MRT (meta reinforcement fine-tuning) and VinePPO score intermediate steps \citep{mrt,vine}. Closest to our goal, Markov-state RL compresses histories into estimated states \citep{yuan}. When a failed draft stays visible, as in vLLM prefix caches \citep{vllm}, none enforces draft-free predictions.

\paragraph{Self-distillation and consistency.}
To align next-token predictions directly, self-distillation is a natural choice. Normally, the teacher sees extra helpful context---solutions or feedback \citep{distill,sdpo}, contrasting hints \citep{rlcsd}, peer rollouts in multi-rollout on-policy distillation (MOPD) \citep{mopd}, or full instructions from a frozen teacher in canonical-context on-policy distillation (CCOPD) \citep{ccopd}. Consistency losses match dropout or distant prefixes \citep{rdrop,spar}. MPO works the opposite way (Table~\ref{tab:related}): only the student sees the failed draft, while the same model on the clean state guides it without teacher gradients (Section~\ref{sec:ablation}, Appendix~\ref{app:controls4b}).

\section{\textsc{OOD-History-Triplet}}%
\label{sec:motivation}
\paragraph{Triplet design.}
We now formalize \textsc{OOD-History-Triplet}, our out-of-distribution (OOD) benchmark separating same-problem interference from generic context length. For each problem $q$, we give a valid partial derivation---the \emph{working state} $s$---under three prompts sharing $(q,s)$ (Figure~\ref{fig:motivation}a). \emph{Clean} omits prior attempts; \emph{Unrelated} prepends another problem's failed draft inside an explicit discard block (labeled obsolete; Appendix~\ref{app:prompts}); \emph{Wrong} uses the exact same discard header with a length-matched failed draft on $q$.

\paragraph{Problems, states and drafts.}
We select 825 held-out problems---286 at levels 3--5 from MATH-500 \citep{math,math500} and 539 from OlympiadBench \citep{olymp}---verified by lexical and 13-gram matching to exclude our RL training pool (Section~\ref{sec:setup}). Each state $s$ is extracted from early steps of the reference solution and screened for answer cues (Appendix~\ref{app:construction}).

To avoid favoring any solver, drafts come from Qwen2.5-Math-1.5B-Instruct \citep{qwenmath} and Qwen2.5-0.5B-Instruct \citep{qwen2}. Filtering answer collisions and lexical overlap keeps pairs within five tokens across all tokenizers (median gap 1), yielding 2,475 prompts ($825{\times}3$).

\paragraph{Decomposing interference.}
Let $C$, $U$ and $W$ be accuracy on Clean, Unrelated and Wrong. Since Clean omits the draft and discard header, $C-W$ mixes format/length effects with same-problem interference:
\[
 C-W = \underbrace{(C-U)}_{\text{length \& header}} + \underbrace{(U-W)}_{G_{\mathrm{sem}}}.
\]
Fixing the header and length, the \emph{matched gap} $G_{\mathrm{sem}}{=}U{-}W$ isolates the extra loss from a same-problem error (content, overlap and decoy answer). Relative to GRPO \citep{grpo}, gap reduction is
\[
 D = G_{\mathrm{sem}}^{\mathrm{GRPO}} - G_{\mathrm{sem}}^{\mathrm{method}} = \Delta W - \Delta U,
\]
where $\Delta W$ and $\Delta U$ are gains over GRPO. Since a drop in $U$ alone can inflate $D$, we read $D$ with $\Delta W$ and all three accuracies (Table~\ref{tab:all_scores}). Unrelated anchors evaluation; Clean defines the target we next train MPO to match.

\section{Markov-Consistent Policy Optimization}%
\label{sec:method}
In Figure~\ref{fig:motivation}a, once the solver recovers $x=1,2$, it should ignore $6$. For policy $\pi_\theta$, when problem $q$ and state $s$ suffice, continuation $y$ should be independent of draft $h$ given $(q,s)$---\emph{conditional Markov consistency}:
\[
 Y \perp H \mid (Q,S),\quad
 \pi_\theta(y\mid q,h,s)=\pi_\theta(y\mid q,s).
\]
Uppercase letters denote random variables, and $H$ includes the empty history. Figure~\ref{fig:method} and Algorithm~1 (Appendix~\ref{app:implementation}) illustrate the three steps of MPO under the default Qwen configuration.

\paragraph{Step 1. Rollouts and pairing.}
For each problem $q$, the rollout policy $\pi_{\mathrm{old}}$ generates $G{=}8$ responses (rollouts) and grades their answers. Each \emph{collection} (from one snapshot $\pi_{\mathrm{old}}$) mixes \emph{original} problems with queued \emph{re-entry} states (below), split into balanced batches.

Only \emph{mixed} original groups (both passes and failures) supply pairs for \emph{screening}, our loss against draft interference. We split a pass at 30--60\% into state $s$ (no final answer) and suffix $y$ ($\ge 32$ tokens; intermediate steps may err), and draw $h$ ($\le 500$ tokens) from a same-group failure (up to 2 pairs/group, 1,024 suffix tokens; Appendix~\ref{app:implementation}).

Because screening uses draft-free predictions on $s$ as its teacher, the solver must stay fluent without a draft. We queue eligible $(q,s)$ from mixed original groups in arrival order and reserve up to $r{\le}1/8$ of the next collection for these \emph{clean re-entry} groups. These groups receive only outcome supervision.

\paragraph{Step 2. Dual supervision.}
Each update combines two signals (Figure~\ref{fig:method}): \emph{screening} against draft drift and \emph{outcome-level GRPO} for correctness.

\emph{Screening.} Free-form rollouts under Clean and Wrong diverge early. Instead, we replay the same suffix $y$ under \emph{Clean} $c{=}(q,s)$ and \emph{Wrong} $w{=}(q,h,s)$ ($h$ marked obsolete) using \emph{teacher forcing} on prefix $y_{<t}$:
\[
 p_t = \pi_\theta(\cdot\mid c,y_{<t}),\qquad
 u_t = \pi_\theta(\cdot\mid w,y_{<t}).
\]
Forward KL weights every token by its draft-free probability $p_t$, capturing uncertainty when multiple continuations fit (Section~\ref{sec:ablation}). We recompute $p_t$ with stop-gradient ($\sg$) to update only $u_t$, averaging over tokens and then pairs $\mathcal{P}$:
\begin{equation}
 \mathcal{L}_{\mathrm{screen}}
 = \sum_{(c,w,y)\in\mathcal{P}}\sum_{t=1}^{|y|}
   \frac{\KL\!\bigl(\sg[p_t]\parallel u_t\bigr)}{|\mathcal{P}|\,|y|}.
 \label{eq:screen}
\end{equation}
In Figure~\ref{fig:motivation}a, after \emph{the sum is}, KL detects probability shifting from $3$ to $6$ even when $3$ stays top-1, whereas an answer-only grader misses it.

Per token, the KL gradient on \emph{Wrong} logits is $u_t{-}p_t$ (Appendix~\ref{app:implementation}). By Pinsker's and Jensen's inequalities, $\sqrt{\mathcal{L}_{\mathrm{screen}}/2}$ bounds mean one-step total variation on replayed prefixes.

\emph{Outcome rewards.} Because both passes can agree on a wrong answer, we also optimize final answers on all groups with clipped GRPO \citep{grpo,deepseekr1}. From binary rewards $r_i$ (group mean $\bar r$, population SD $\sigma_r$, stabilizer $\varepsilon_A{=}10^{-6}$), we compute the group advantage:
\[
 A_i = \frac{r_i - \bar r}{\sigma_r + \varepsilon_A}.
\]
Let $L_{it}$, $L^{\mathrm{old}}_{it}$ and $L^{\mathrm{ref}}_{it}$ be token-$t$ log probabilities under $\pi_\theta$, $\pi_{\mathrm{old}}$ and frozen $\pi_{\mathrm{ref}}$ (Base; logits divided by $\tau{=}0.7$, no top-$p$; Appendix~\ref{app:implementation}). With clip radius $\varepsilon_c{=}0.2$ and clamp bound $c_\delta{=}15$, we form
\begin{equation*}
\begin{aligned}
 \rho_{it} &= \exp(L_{it}{-}L^{\mathrm{old}}_{it}),\\
 \tilde\rho_{it} &= \operatorname{clip}(\rho_{it},\,1{-}\varepsilon_c,\,1{+}\varepsilon_c),\\
 \delta_{it} &= \operatorname{clamp}(L^{\mathrm{ref}}_{it}{-}L_{it},\,-c_\delta,\,c_\delta).
\end{aligned}
\end{equation*}
With weight $\beta{=}0.01$ and the $K_3$ KL estimator ($e^{\delta_{it}}{-}1{-}\delta_{it}$), the group loss over response lengths $T_i$ is
\begin{equation}
\begin{aligned}
 \mathcal{L}_{\mathrm{RL}}
   &= \frac{1}{G}\sum_{i=1}^{G}
        \frac{1}{T_i}\sum_{t=1}^{T_i}\ell_{it},\\[1pt]
 \ell_{it} &= -\!\min\!\bigl(\rho_{it}A_i,\tilde\rho_{it}A_i\bigr) \\
 &\quad + \beta\bigl(e^{\delta_{it}}{-}1{-}\delta_{it}\bigr).
\end{aligned}
\label{eq:grpo}
\end{equation}
If all rewards agree, $A_i{=}0$ and only the reference penalty remains.

\paragraph{Step 3. Norm-capped fusion.}
Simply summing $\mathcal{L}_{\mathrm{RL}}{+}\lambda\mathcal{L}_{\mathrm{screen}}$ can let screening overwhelm RL, since global clipping preserves their norm ratio. For $g_R{=}\nabla\mathcal{L}_{\mathrm{RL}}$, $g_S{=}\nabla\mathcal{L}_{\mathrm{screen}}$, weight $\lambda{=}0.05$, cap $\gamma{=}0.20$ and $\varepsilon{=}10^{-12}$, we rescale $g_S$:
\begin{equation}
\begin{aligned}
 g &= g_R + \alpha\lambda g_S, \\
 \alpha &= \min\!\left(1,\frac{\gamma\,\|g_R\|_2}{\lambda\|g_S\|_2+\varepsilon}\right).
\end{aligned}
\label{eq:fusion}
\end{equation}
We skip screening if $\|g_R\|_2{\le}\varepsilon$; otherwise Eq.~\eqref{eq:fusion} caps $\|\alpha\lambda g_S\|_2{\le}\gamma\|g_R\|_2$ before global clipping ($1.0$) and AdamW. Even for opposing gradients, Cauchy--Schwarz gives
\begin{equation}
\begin{aligned}
 \langle g_R, g \rangle
   &= \|g_R\|_2^2 + \langle g_R, \alpha\lambda g_S \rangle \\
   &\ge (1{-}\gamma)\|g_R\|_2^2 > 0.
\end{aligned}
 \label{eq:descent}
\end{equation}
For $g_R{\ne}0$, $-g$ is an RL descent direction without gradient projection \citep{pcgrad} ($1{-}\gamma{=}0.80$; AdamW may still rotate the step).

\begin{table*}[!t]
\centering
\scriptsize\renewcommand{\arraystretch}{1.14}\setlength{\tabcolsep}{1.55pt}
\setlength{\aboverulesep}{0.8pt}\setlength{\belowrulesep}{1.0pt}
\renewcommand{\tabcite}[1]{\textnormal{\fontsize{6.4}{7.5}\selectfont\citep{#1}}}
\resizebox{\textwidth}{!}{%
\begin{tabular}{@{}clccccccccccc@{}}
\toprule
\multirow{3}{*}[-0.65ex]{\tabhead{Model}} & \multirow{3}{*}[-0.65ex]{\tabhead{Policy}} & \multicolumn{5}{c}{\tabhead{OOD-HISTORY-TRIPLET (Avg@16 / Pass@16)}} & \multicolumn{5}{c}{\tabhead{Single-Turn In-Domain Math (Avg@16 $\uparrow$)}} & \tabhead{OOD Sci.\ $\uparrow$} \\
\cmidrule(lr){3-7}\cmidrule(lr){8-12}\cmidrule(lr){13-13}
 & & \uphead{Clean} & \uphead{Unrelated} & \uphead{Wrong} & \downhead{$G_{\mathrm{sem}}$} & \shortstack{\tabhead{Wrong}\\\uphead{Pass@16}} & \uphead{MATH-500} & \shortstack{\tabhead{Minerva}\\\uphead{Math}} & \shortstack{\tabhead{Olympiad}\\\uphead{Bench}} & \shortstack{\tabhead{AIME}\\\uphead{2024--25}} & \uphead{Math-4} & \shortstack{\tabhead{GPQA-}\\\uphead{Diamond}} \\
\midrule
 & Base & 37.83 & 37.37 & 27.42 & \second{9.95} & \second{59.03} & 52.95 & 20.08 & 25.07 & 5.62 & 25.93 & 23.67 \\
 & \tabGRPO & \best{41.24} & 38.67 & 27.06 & 11.61 & 57.09 & 59.99 & 21.85 & 26.62 & \second{6.35} & 28.70 & \best{26.26} \\
 & \tabDAPO & 40.70 & \second{39.18} & 27.54 & 11.64 & 58.06 & \second{61.04} & \second{22.22} & \second{27.33} & 5.42 & \second{29.00} & \second{25.63} \\
 & \tabMRT & 37.85 & 37.97 & 27.12 & 10.85 & 58.42 & 54.15 & 19.49 & 24.99 & 5.10 & 25.93 & 21.97 \\
 & \tabVinePPO & 40.43 & \best{39.25} & \second{28.00} & 11.25 & 58.18 & 58.25 & 20.54 & 26.87 & \best{6.67} & 28.08 & 23.71 \\
 & \tabSCoRe & \second{40.73} & 37.90 & 27.50 & 10.40 & 58.79 & 58.31 & 21.74 & 26.49 & 5.73 & 28.07 & 23.90 \\
\methodrow \modelcell{7}{Phi-4-mini-Instruct}{phi4mini} & \oursname{MPO}~\textnormal{\scriptsize(Ours)} & 39.93 & 39.08 & \best{31.54} & \best{7.54} & \best{62.18} & \best{61.06} & \best{22.43} & \best{27.83} & 5.94 & \best{29.31} & 23.99 \\
\midrule
 & Base & 49.83 & 31.09 & 23.00 & 8.09 & \second{54.42} & 67.39 & 24.61 & 30.84 & 8.23 & 32.77 & 16.35 \\
 & \tabGRPO & \second{55.11} & 28.39 & 21.52 & 6.86 & 50.18 & \second{75.51} & 31.11 & \best{39.00} & \best{11.35} & \second{39.25} & 19.26 \\
 & \tabDAPO & 54.92 & 23.20 & 17.83 & 5.36 & 44.48 & 75.38 & \second{31.50} & \second{38.97} & 11.04 & 39.22 & \second{21.46} \\
 & \tabMRT & 53.42 & 30.76 & 23.22 & 7.54 & 52.61 & 74.31 & 29.14 & 36.52 & 9.38 & 37.34 & 18.88 \\
 & \tabVinePPO & 54.04 & 26.82 & 21.89 & \second{4.92} & 51.15 & 74.56 & 29.71 & 37.38 & 10.42 & 38.02 & 17.99 \\
 & \tabSCoRe & 52.48 & \second{34.38} & \second{24.14} & 10.23 & 52.61 & 72.92 & 28.47 & 35.91 & 9.06 & 36.59 & 21.15 \\
\methodrow \modelcell{7}{Qwen3-4B-Base}{qwen} & \oursname{MPO}~\textnormal{\scriptsize(Ours)} & \best{56.25} & \best{36.70} & \best{38.86} & \best{$-$2.16} & \best{65.82} & \best{75.91} & \best{32.77} & 38.37 & \second{11.25} & \best{39.57} & \best{24.12} \\
\midrule
 & Base & 53.97 & 51.83 & 35.97 & 15.86 & 59.27 & \second{74.86} & 30.15 & 37.51 & 10.00 & 38.13 & 32.17 \\
 & \tabGRPO & \second{54.14} & \second{51.98} & 34.80 & 17.18 & 57.94 & 74.41 & 31.25 & \second{37.91} & 9.69 & \second{38.32} & 32.48 \\
 & \tabDAPO & 53.37 & 51.10 & 34.45 & 16.64 & 57.58 & 74.24 & 31.02 & 37.36 & 9.38 & 38.00 & \second{33.59} \\
 & \tabMRT & 53.16 & 51.19 & 34.76 & 16.43 & 59.15 & 73.70 & 30.08 & 37.15 & \best{10.52} & 37.86 & 33.05 \\
 & \tabVinePPO & 53.29 & 51.48 & \second{38.30} & \second{13.18} & 60.36 & 73.85 & \second{31.27} & 36.06 & \second{10.31} & 37.87 & 31.66 \\
 & \tabSCoRe & 53.86 & 51.96 & 35.60 & 16.36 & \second{60.73} & 74.62 & \best{31.46} & 37.30 & 9.06 & 38.11 & \best{35.13} \\
\methodrow \modelcell{7}{Qwen2.5-7B-Instruct}{qwen2} & \oursname{MPO}~\textnormal{\scriptsize(Ours)} & \best{54.33} & \best{52.86} & \best{50.51} & \best{2.36} & \best{73.45} & \best{75.53} & 30.54 & \best{38.22} & 9.06 & \best{38.34} & 32.80 \\
\bottomrule
\end{tabular}%
}
\caption{\tabletitle{Triplet and single-turn accuracy ($K{=}16$, \%).} $G_{\mathrm{sem}}{=}U{-}W$ (pp); Math-4, Avg@16 and Pass@16 are defined in Section~\ref{sec:setup}. Bold/underline mark 1st/2nd. Qwen2.5-7B GRPO uses $K_3$ clamping; paired 95\% CIs and checks appear in Appendix~\ref{app:k16}.}
\label{tab:main}
\label{tab:all_scores}
\end{table*}

\begin{figure*}[!t]
\centering
\includegraphics[width=\textwidth]{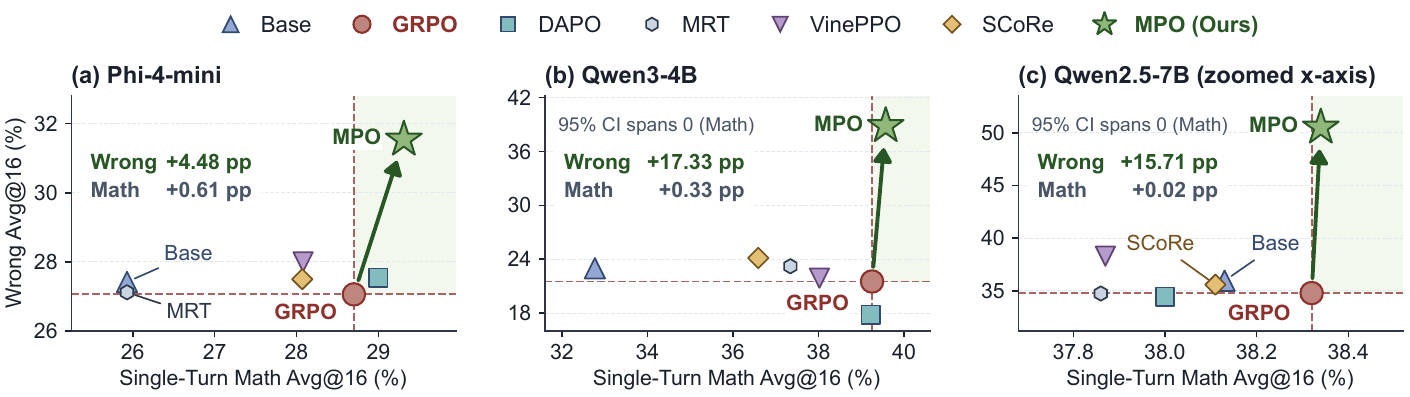}
\caption{\tabletitle{Single-turn math accuracy versus Wrong recovery.} Axes vary by panel. Shading marks higher point estimates than GRPO on both axes. Gains use unrounded scores (Table~\ref{tab:main}).}
\label{fig:pareto}
\end{figure*}

\paragraph{Inference.}
Screening and clean re-entry are used only during training. At inference time, MPO generates a continuation from the given context in a single decoding pass, without a draft-free teacher or a separate correction step.

\section{Experiments and Analysis}%
\label{sec:results}
\subsection{Experimental setup}%
\label{sec:setup}
Because MPO removes its draft-free teacher at test time, we test whether training-only consistency improves single-pass recovery on all 825 \textsc{OOD-History-Triplet} problems (Figure~\ref{fig:motivation}a) while preserving 1,699 single-turn problems.

We compare MPO against the five RL baselines in Table~\ref{tab:related} on Phi-4-mini-Instruct (Phi), Qwen3-4B-Base (4B), and Qwen2.5-7B-Instruct (7B), training all policies on the same 16,542 DAPO-Math-17K problems (Tables~\ref{tab:config}--\ref{tab:baselines}) with GRPO as our reference. In Table~\ref{tab:main}, we sample $K{=}16$ responses per prompt and report Avg@$K$, Pass@$K$, and Maj@$K$ across four math benchmarks (Math-4) plus GPQA-Diamond (Pub5), with paired 95\% bootstrap CIs (Appendix~\ref{app:k16}) and seed 42--44 mean~$\pm$~SD.

\begin{table*}[!t]
\centering
\tabsetup\tabcompact{3.2pt}\renewcommand{\arraystretch}{1.12}
\begin{tabular*}{\textwidth}{@{\extracolsep{\fill}}llrrrrr@{}}
\toprule
\tabhead{Model} & \tabhead{Comparison policy} & \tabhead{Rollouts} & \tabhead{Control} & \tabhead{MPO} & \tabhead{Gain [95\% CI] (pp)} & \tabhead{Holm $p$} \\
\midrule
4B & Dirty-Context \tabGRPO & 132,336 & 26.52 & \best{37.71} & \gain*{$+11.19$} $[9.79,12.59]$ & 0.00020 \\
4B & Frozen CCOPD-style teacher~\tabCCOPD & 132,336 & 36.06 & \best{37.71} & \gain*{$+1.65$} $[0.58,2.70]$ & 0.00615 \\
\midrule
7B & \tabGRPO{} (345 updates) & 132,336 & 35.58 & \best{50.98} & \gain*{$+15.41$} $[13.62,17.23]$ & 0.00020 \\
7B & \tabGRPO{} (394 updates) & 151,008 & 36.34 & \best{50.51} & \gain*{$+14.17$} $[12.39,15.95]$ & 0.00020 \\
\bottomrule
\end{tabular*}
\caption{\tabletitle{Wrong Avg@16 (\%) at matched training budgets, seed 42.} The 4B controls (defined in Section~\ref{sec:ablation}) use 345 updates; 7B also matches batch size and per-update learning rate. Holm correction covers four triplet outcomes per row (4B details in Table~\ref{tab:controls4b_pairs}).}
\label{tab:matched}
\end{table*}

\subsection{Recovery across three backbones}%
\label{sec:main_results}%
\label{sec:cross_model}
Under this single-pass protocol, Table~\ref{tab:main} shows MPO achieves the highest Wrong Avg@16 and Pass@16 on all three backbones, lifting recovery by 4.48--17.33~pp over GRPO while matching or slightly improving single-turn Math-4 ($+0.02$--$0.61$~pp; Figure~\ref{fig:pareto}, Qwen intervals include zero).

Comparing Table~\ref{tab:main}'s Unrelated and Wrong columns separates length tolerance from decoy resistance: standard GRPO drops 6.86--17.18~pp across the three backbones, whereas MPO satisfies $\Delta W>\Delta U>0$ on every model (Table~\ref{tab:gapintervals}), cutting $G_{\mathrm{sem}}$ by 4.08--14.83~pp ($D$, Section~\ref{sec:motivation}) and erasing 86\% of GRPO's gap on 7B (Figure~\ref{fig:motivation}b).

Both $\Delta W$ and $D$ remain positive under answer-cue, copy, and format filters and across every subset ($D$ in pp for Phi/4B/7B, unadjusted $p{\le}0.0072$): MATH-500 ($5.29/11.76/15.67$), OlympiadBench ($3.43/7.57/14.38$), 1.5B ($5.10/8.38/16.48$), and 0.5B drafts ($2.56/9.98/12.37$). Accordingly, MPO cuts Wrong verbatim copying---10.48\%$\to$4.57\% (Phi), 1.68\%$\to$0.43\% (4B), 3.60\%$\to$0.64\% (7B)---with low truncations (0.32--2.83\%; Table~\ref{tab:inventory}), and 151-component donor resampling (Appendix~\ref{app:construction}) keeps all 95\% CIs for $D$ well above zero ($[2.88,5.31]$, $[7.16,10.84]$, $[12.81,16.91]$~pp).

Nor do extra rollouts or seed variance explain these gains: at GRPO's exact budget, 4B MPO-88 keeps 93\% of its full Wrong gain, Table~\ref{tab:matched} confirms 7B's $+14.17$--$15.41$~pp lead under matched schedules and order (token counts may differ), and seeds 42--44 sustain higher Wrong and smaller $G_{\mathrm{sem}}$ on 4B and Phi (MPO-Dense, extending screening across group types at matched rollouts; Table~\ref{tab:multiseed}, Appendix~\ref{app:implementation}).

\begin{figure*}[!t]
\centering
\includegraphics[width=\textwidth]{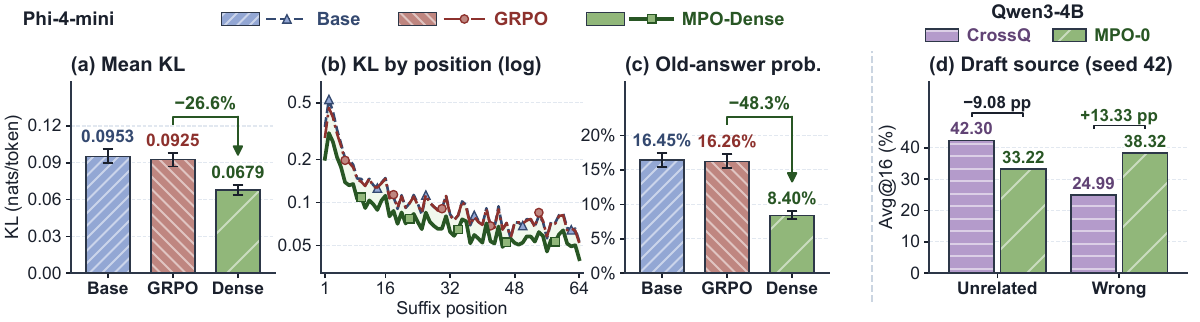}
\caption{\tabletitle{Sensitivity to a discarded draft.} KL compares Clean with Wrong at the same prefix within each policy (reaching continuations per position). Old-answer probability is measured after \texttt{\textbackslash{}boxed\{} on Wrong. Whiskers give 95\% bootstrap intervals; Table~\ref{tab:crossq_reversal} extends (d) to three seeds.}
\label{fig:conditional_kl}
\end{figure*}

\begin{table*}[!t]
\centering
\tabsetup\tabspace{3.2pt}\renewcommand{\arraystretch}{1.04}
\begin{tabular}{@{}w{l}{98pt}w{l}{42pt}*{6}{w{r}{45pt}}@{}}
\toprule
& & \multicolumn{3}{c}{\tabhead{Qwen3-4B}~\tabcite{qwen}} & \multicolumn{3}{c}{\tabhead{Phi-4-mini}~\tabcite{phi4mini}} \\
\cmidrule(lr){3-5}\cmidrule(lr){6-8}
\tabhead{Policy} & \tabhead{Prompt} & \uphead{Avg@8} & \uphead{Maj@8} & \downhead{Anch.} & \uphead{Avg@8} & \uphead{Maj@8} & \downhead{Anch.} \\
\midrule
\tabGRPO & Neutral & 21.73 & 22.67 & 41.21 & 27.24 & 29.94 & 55.88 \\
\tabGRPO & Strong  & 19.55 & 18.42 & 23.39 & 32.33 & 37.58 & 41.58 \\
\oursrow \oursname{MPO / MPO-Dense} & Neutral & \best{38.70} & \best{41.58} & \best{19.76} & \best{34.89} & \best{40.00} & \best{38.79} \\
\bottomrule
\end{tabular}
\caption{\tabletitle{Prompting and voting on 825 Wrong prompts (\%).} Anch.\ (anchoring) tracks how often the discarded answer wins the vote under Neutral or Strong prompts (Section~\ref{sec:multiseed}). Bold marks best scores; Appendix~\ref{app:diagnostic} gives rules and tests.}
\label{tab:strong_prompt}
\end{table*}

\subsection{Which training drafts help recovery?}%
\label{sec:crossq}
Since Table~\ref{tab:main} shows MPO's sharpest gains on same-problem failures, must training drafts come from the same problem, or does any length-matched failure suffice? On 4B, we compare MPO-0 (same-problem pairs) against CrossQ (cross-problem length-matched failures) at $r{=}0$ under identical loss, initial adapter, question order, and budget (hardware/trajectories differ; Appendix~\ref{app:crossq}).

Figure~\ref{fig:conditional_kl}d reveals a sharp crossover driven by training-draft match: because each policy learns to filter the interference distribution it trains on, MPO-0 beats CrossQ by 11.20~pp on Wrong across seeds 42--44 (Table~\ref{tab:seed_effects}), yet swapping solely to an unrelated test draft reverses their ranking in every seed (Table~\ref{tab:crossq_reversal}). Evaluating on unrelated distractions alone would therefore consistently select CrossQ even when the goal is recovering from same-problem failures.

These opposite-signed contrasts $\delta_W$ and $\delta_U$ (MPO-0 minus CrossQ) yield an interaction $I{=}\delta_W{-}\delta_U$ averaging $19.42{\pm}3.90$~pp across seeds ($19.21{\pm}3.43$~pp under one decoding engine). At seed 42, this reversal holds on exact length matches across all three tokenizers (Table~\ref{tab:crossqfilters}), within each dataset, and under answer/format filters, with a donor-component 95\% CI of $[11.66,15.01]$~pp for $\delta_W$ and leave-one-component-out $I\in[21.98,22.63]$~pp (Appendix~\ref{app:crossqfilters}).

\subsection{Training controls and ablations}%
\label{sec:ablation}
Having established \emph{which} drafts to pair, we next test \emph{why} reversed self-distillation needs token-level KL, an online teacher, and clean re-entry. First, because outcome RL might ignore dirty drafts if trained directly on them, Table~\ref{tab:matched} evaluates Dirty-Context GRPO (Eq.~\eqref{eq:grpo} with failed drafts visible): equal-budget MPO-88 still leads by $+11.19$~pp on Wrong, proving answer-level rewards alone cannot stop draft drift.

Second, freezing the draft-free teacher at Base (CCOPD-style \citep{ccopd}) under the same schedule confirms co-evolution matters: online reversed self-distillation lifts Clean and Wrong (Table~\ref{tab:matched}, $+1.65$~pp; Table~\ref{tab:ablation}) while halving gradient conflicts ($\cos(g_R,g_S)<-0.05$). Likewise, screening mixed groups only (at $r{\le}3/8$; Table~\ref{tab:ablation}) halves conflicts (11.88\% vs.\ 23.77\%) with slightly higher Wrong (38.08\% vs.\ 37.64\%) from under one-third the pairs (9,201 vs.\ 30,928).

Finally, why prefer soft forward KL (Eq.~\eqref{eq:screen}) over hard-label cross-entropy (CE) on passing suffixes? Forward KL preserves mass on valid alternatives---provided clean re-entry keeps this teacher reliable. Across three schedules and seeds 42--44 (18 checkpoints; Figure~\ref{fig:kl_ce_reentry}), omitting re-entry lets CE lead on Wrong only by degrading Clean in every seed ($-4.81{\pm}0.56$~pp, Holm $p{=}0.00015$; Table~\ref{tab:kl_ce_reentry}). Adding clean re-entry flips the result: forward KL holds Clean near 56\% and wins all six paired Wrong contrasts ($+6.51$~pp at 88 collections, $+6.97$~pp at 101; Table~\ref{tab:seed_effects}, Holm $p{=}0.00015$). At equal budget, re-entry shifts the Wrong KL$-$CE advantage by $+9.66{\pm}1.29$~pp (all donor-component 95\% CIs $>0$; Table~\ref{tab:kl_ce_paired}) and Unrelated by $+12.75{\pm}3.32$~pp (descriptive; Appendix~\ref{app:kl_ce_reentry}).

\begin{table*}[!t]
\centering
\tabsetup\tabcompact{2.6pt}\renewcommand{\arraystretch}{1.16}
\begin{tabular*}{\textwidth}{@{\extracolsep{\fill}}llrlrr@{}}
\toprule
\tabhead{Task} & \tabhead{Solver} & \tabhead{$N$} & \tabhead{Baseline} & \tabhead{MPO gain [95\% CI] (pp)} & \tabhead{Holm $p$} \\
\midrule
Shared Phi draft & Qwen3-4B & 225 & \tabGRPO & \gain*{$+17.44$} $[13.94,21.11]$ & 0.0002 \\
Shared Phi draft & Qwen3-4B & 225 & \tabSCoRe & \gain*{$+16.56$} $[12.89,20.39]$ & 0.0002 \\
\midrule
GPQA-Diamond~\tabcite{gpqa} & Qwen3-4B & 198 & \tabGRPO & \gain*{$+9.03$} $[6.50,11.62]$ & 0.0004 \\
GPQA-Diamond~\tabcite{gpqa} & Qwen2.5-7B & 198 & \tabGRPO & \gain*{$+5.18$} $[2.34,8.02]$ & 0.0033 \\
\bottomrule
\end{tabular*}
\caption{\tabletitle{Zero-shot transfer of recovery (Avg@8).} Gains use paired scores before rounding. Holm adjustment is specific to each experiment (Appendices~\ref{app:qwen3_deploy} and~\ref{app:gpqa_dirty}).}
\label{tab:transfer}
\end{table*}

\begin{figure*}[!t]
\centering
\includegraphics[width=\textwidth]{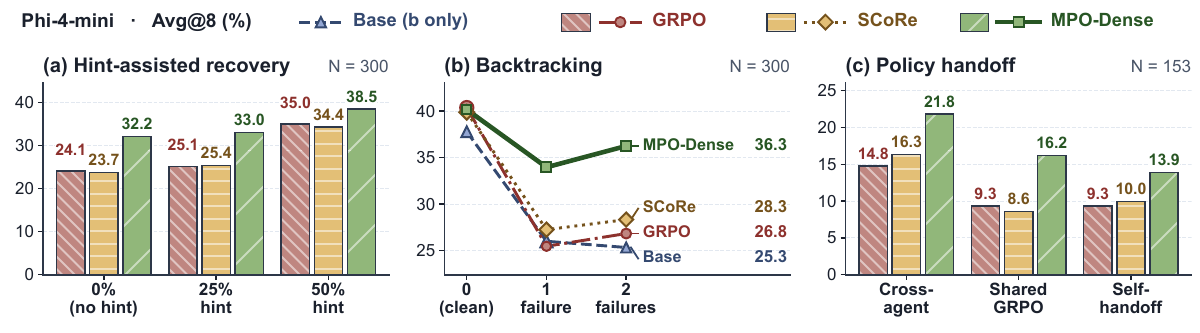}
\caption{\tabletitle{Phi-4-mini workflows (Avg@8).} (a) Hints reveal a fraction of the solution. (b) Backtracking adds 0--2 failures. (c) Drafts come from another policy, GRPO or the solver itself. See Appendix~\ref{app:qwen3_deploy} for clean controls.}
\label{fig:app_scenarios}
\end{figure*}

\subsection{Draft sensitivity and answer recovery}%
\label{sec:multiseed}
\label{sec:cond_kl}
Because forward KL with clean re-entry drives these gains, we next verify whether MPO removes draft-induced token drift internally (Figure~\ref{fig:conditional_kl}a--c) and whether prompting can match it (Table~\ref{tab:strong_prompt}). Replaying identical Clean and Wrong prefixes confirms the mechanism: vs.\ GRPO, mean forward KL (Eq.~\eqref{eq:screen}) drops 23.92\% on 4B MPO and 26.58\% on Phi MPO-Dense (chosen via triplet Wrong; Table~\ref{tab:ablation_scale}), staying compressed across 64 positions on Phi (Figure~\ref{fig:conditional_kl}a--b), while old-answer probability after \texttt{\textbackslash{}boxed\{} (Figure~\ref{fig:conditional_kl}c) nearly halves (16.26\%$\to$8.40\%, net $-7.65$~pp after Clean shift; Table~\ref{tab:cond_kl}).

Can explicit instructions replicate this without training? Table~\ref{tab:strong_prompt} shows they cannot: strongly prompting 4B GRPO cuts anchoring (41.21\%$\to$23.39\%) and individual-draw decoy repetition (31.18\%$\to$14.89\%) yet lowers Avg@8 to 19.55\%, showing that avoiding the old answer alone does not restore sound reasoning. By contrast, neutral 4B MPO lowers anchoring further (19.76\%, Holm $p{=}0.0239$) and more than doubles Maj@8 (41.58\% vs.\ 18.42\%), while adding the strong prompt to 4B MPO degrades its Avg@8 to 30.64\% (Appendix~\ref{app:diagnostic}). Even where strong prompting aids Phi GRPO, neutral MPO beats strongly prompted GRPO on Wrong Avg@8 on both backbones (Holm $p{\le}0.0026$).

\section{Zero-Shot Transfer}%
\label{sec:deployment}
Because Section~\ref{sec:results} fixes the working state on math, we next test whether MPO transfers without retraining ($K{=}8$, drafts marked obsolete) to multi-turn workflows (Figure~\ref{fig:app_scenarios}) and out-of-domain science (Table~\ref{tab:transfer}; useful-history controls in Appendix~\ref{app:useful_history}).

\paragraph{Cross-agent handoffs.}
On 225 problems where 4B solvers inherit the same failed Phi GRPO draft (4,096-token cap), Table~\ref{tab:transfer} shows MPO nearly doubles GRPO (37.28\% vs.\ 19.83\%, $+17.44$~pp) and beats SCoRe by 16.56~pp, with $+9.42$~pp on the 300-item unrelated control (Appendix~\ref{app:qwen3_deploy}). On 153 problems missed by all Phi policies (Figure~\ref{fig:app_scenarios}c), MPO-Dense beats GRPO by 7.02~pp on cross-policy handoffs and 6.87~pp on a shared GRPO draft despite a $-0.90$~pp Clean difference (26.88\% vs.\ 27.78\%), confirming that handoff gains stem from interference resistance rather than clean-state drift.

\paragraph{Reviewer hints and backtracking.}
In Figure~\ref{fig:app_scenarios}a, MPO-Dense leads GRPO by $\approx$8~pp with 0\% or 25\% reference hints, narrowing to 3.46~pp at 50\% as half-solutions anchor the path. Under iterative backtracking on 300 items (Figure~\ref{fig:app_scenarios}b), MPO-Dense holds its lead as failures accumulate ($+8.50$~pp after one, $+9.42$~pp after two), matching exploratory 4B runs ($+8.18$~pp; Appendix~\ref{app:qwen3_deploy}).

\paragraph{Science transfer.}
To test cross-domain transfer without option-elimination shortcuts, we evaluate 198 GPQA-Diamond questions \citep{gpqa} by pairing each Llama-3.1-8B-Instruct failure \citep{llama3} with an unrelated draft ending in the same wrong letter. Without science training, both Qwen MPO models pick that decoy less often on Wrong and beat GRPO in Avg@8 ($+9.03$~pp on 4B, $+5.18$~pp on 7B; Table~\ref{tab:transfer}) and Wrong Pass@8 (63.13\% vs.\ 43.94\% on 4B; 61.11\% vs.\ 48.99\% on 7B; Table~\ref{tab:gpqa_dirty_main}). Even with the wrong letter fixed, $G_{\mathrm{sem}}$ narrows by 4.36~pp on 4B and 6.00~pp on 7B---reaching $+0.06$~pp on 7B (99-pair cluster CIs $[1.07,7.64]$ and $[2.40,9.60]$~pp; 4.72 and 6.19~pp excluding the single steered-draft pair, Table~\ref{tab:gpqa_dirty_diff}, Appendix~\ref{app:gpqa_dirty}).

\paragraph{Useful history, instruction boundaries, and serving cost.}
Because filtering discarded drafts could over-suppress valid context or live updates, we verify boundary behavior on verified scratchwork ($N{=}300$; Table~\ref{tab:useful_scores}, Appendix~\ref{app:useful_history}): MPO gains $+4.79$~pp (4B) and $+2.50$~pp (7B) over no history with no loss vs.\ GRPO. For a negation inside a discarded block ($N{=}187$), MPO cuts erroneous compliance by 4.88~pp (4B) and 33.62~pp (7B) while recovering the original answer by $+3.61$~pp and $+23.26$~pp, though 7B also follows active updates 8.22~pp less often (see Limitations). Across 100 vLLM \citep{vllm} prefix-reuse requests (4,096 cap; Appendix~\ref{app:qwen3_deploy}), this recovery adds 326.1 output tokens ($[66,585]$) and 1,834~ms ($[131,3{,}528]$) per query.

\section{Conclusion}%
\label{sec:conclusion}
We show that lingering same-problem failures degrade RLVR reasoning even from a valid state, with GRPO dropping 6.86--17.18~pp from Unrelated to Wrong on \textsc{OOD-History-Triplet} (825 triplets). By reversing self-distillation---using the policy's own draft-free view as an online teacher with forward KL, clean re-entry to keep it reliable, and norm-capped GRPO---MPO lifts single-pass recovery by 4.48--17.33~pp and cuts $G_{\mathrm{sem}}$ by 4.08--14.83~pp across three backbones while matching or slightly improving single-turn math. Without retraining, MPO also transfers to cross-agent handoffs ($+17.44$~pp on 225 Phi-4-mini failures), multi-step backtracking ($+8.50$--$9.42$~pp), and GPQA-Diamond ($+5.18$--$9.03$~pp). Practically, evaluating recovery requires fixing the working state alongside length-matched unrelated drafts.

\section*{Limitations}
MPO relies on an external signal to mark obsolete drafts and assumes the remaining state suffices to continue; while placing binding constraints outside discarded blocks mitigates over-suppression in practice, automatically detecting obsolete attempts without dampening live updates (e.g., 7B's 8.22~pp lower compliance on active negation updates; Table~\ref{tab:useful_scores}) remains open. To enable matched-budget controls, five RL baselines, and multi-seed ablations under finite compute, our experiments train LoRA adapters on verifiable English math up to 7B parameters, leaving larger models, full-parameter RL, code, tool use, and open-ended dialogue for future work. Finally, Eq.~\eqref{eq:screen} bounds one-step divergence on replayed prefixes rather than formally guaranteeing invariance during free-form generation.

\section*{Ethical Considerations}

A user may revise a solution while retaining constraints stated in the original draft. Marking the entire draft obsolete can suppress those constraints. In a reasoning workflow, binding instructions and safety constraints should stay outside discarded blocks. Systems should check whether the solver follows active updates, since prompt placement alone does not guarantee compliance (Appendix~\ref{app:useful_history}). All experiments use public benchmarks and open-weight models under their respective licenses.

\hyphenation{Huai-xiu Cour-ville}
\bibliography{refs}

\appendix
\setcounter{topnumber}{4}
\setcounter{bottomnumber}{3}
\setcounter{totalnumber}{6}
\setcounter{dbltopnumber}{4}
\renewcommand{\topfraction}{0.92}
\renewcommand{\bottomfraction}{0.88}
\renewcommand{\textfraction}{0.06}
\renewcommand{\dbltopfraction}{0.92}
\renewcommand{\dblfloatpagefraction}{0.85}
\renewcommand{\floatpagefraction}{0.85}
\setlength{\dbltextfloatsep}{8pt plus 2pt minus 1.5pt}
\setlength{\textfloatsep}{7pt plus 2pt minus 1.5pt}
\setlength{\dblfloatsep}{6pt plus 1.5pt minus 1.5pt}
\setlength{\floatsep}{6pt plus 1.5pt minus 1.5pt}
\section{Implementation and Reproducibility}%
This appendix details the MPO algorithm, prompt templates, training hyperparameters, and external baseline configurations supporting Sections~\ref{sec:method} and~\ref{sec:setup}.

\subsection{MPO pseudocode and implementation details}%
\label{app:implementation}
Algorithm~1 traces a Qwen3-4B MPO training run over problem stream $\mathcal D$ up to rollout budget $B$. Each collection draws $n$ groups from one policy snapshot $\pi_{\mathrm{old}}$ and splits them into balanced update batches; CrossQ reassigns drafts prior to this split (Appendix~\ref{app:crossq}).

\par\vspace{4pt}
\noindent\begin{minipage}{\columnwidth}\raggedright
\footnotesize
\colorlet{algkw}{gaincolor}
\definecolor{algstage}{HTML}{EDF6E8}
\definecolor{algrule}{HTML}{91B77A}
\paneltitle{Algorithm 1}{Markov-Consistent Policy Optimization (MPO)}
\vspace{4pt}
\makebox[3.2em][l]{\algkw{Input:}}$\pi_\theta$, $\pi_{\mathrm{ref}}$, stream $\mathcal{D}$, budget $B$, $\lambda{=}0.05$, $\gamma{=}0.20$.\par
\makebox[3.2em][l]{\algkw{Init:}}First-in, first-out (FIFO) queue $F \leftarrow \varnothing$, rollout count $b \leftarrow 0$.\par
\vspace{4pt}{\color{algrule}\hrule height .55pt}\vspace{4pt}
\setlength{\baselineskip}{11pt}
\algln{1}\algkw{while} $b < B$ \algkw{do}\par
\algln{2}\hspace{0.8em}Pop $\le\!\lfloor n/8 \rfloor$ states $(q,s)$ from $F$; fill rest from $\mathcal{D}$.\par
\algln{3}\hspace{0.8em}Draw $G{=}8$ per group. Compute $r_i,A_i$. $b{\leftarrow}b{+}Gn$.\par
\algln{4}\hspace{0.8em}Enqueue valid $(q,s)$ from mixed orig.\ groups in $F$.\par
\vspace{2pt}
\algln{5}\hspace{0.8em}\algkw{for each} balanced batch \algkw{do}\algcm{orig./re-entry}\par
\algln{6}\hspace{1.6em}$g_R \leftarrow \nabla_\theta \mathcal{L}_{\mathrm{RL}}$\algcm{Eq.~\eqref{eq:grpo}}\par
\algln{7}\hspace{1.6em}Build $\mathcal{P}{=}\{(c,w,y)\}$ (mixed orig.\ only).\algcm{$(s,y),h$}\par
\algln{8}\hspace{1.6em}$g_S \leftarrow \nabla_\theta \mathcal{L}_{\mathrm{screen}}(\mathcal{P})$ with $\sg[p_t]$.\algcm{Eq.~\eqref{eq:screen}}\par
\algln{9}\hspace{1.6em}$\alpha{\leftarrow}\min(1,\gamma\|g_R\|_2/(\lambda\|g_S\|_2{+}\varepsilon))$.\algcm{Eq.~\eqref{eq:fusion}}\par
\algln{10}\hspace{1.6em}Step AdamW with $\mathrm{clip}(g_R + \alpha\lambda g_S)$.\par
\vspace{2pt}
\algln{11}\algkw{return} $\pi_\theta$.\par
\vspace{4pt}{\color{algrule}\hrule height .55pt}\vspace{4pt}
{\fontsize{8}{9.5}\selectfont\color{algcm}
\hangindent=3.6em\makebox[3.6em][l]{\algkw{Notes:}}Skip screening if $\|g_R\|_2{\le}10^{-12}$. Use $\varepsilon{=}10^{-12}$.\newline
$B$ counts rollouts. MPO-0 sets $r{=}0$. MPO-Dense uses $r{\le}3/8$ and screens all group types.\par}
\vspace{4pt}{\color{algkw}\hrule height .6pt}
\end{minipage}
\par\vspace{5pt}

\paragraph{Scoring and suffix alignment.}
At the start of each collection, we cache $L^{\mathrm{old}}_{it}$ (LoRA adapter enabled) and $L^{\mathrm{ref}}_{it}$ (adapter disabled) using FP32 full-vocabulary log-softmax; sampler log probabilities are retained only for diagnostics. Because Clean and Wrong prompts differ in length during screening, a prompt of length $m$ aligns zero-based logit rows $m{-}1$ through $m{+}|y|{-}2$ to suffix $y$ so both passes predict identical suffix tokens. Both passes share the active adapter so the draft-free pass acts as an online teacher while gradients flow exclusively through Wrong (the frozen-teacher control disables the adapter on Clean; Appendix~\ref{app:controls4b}). Forward KL is computed from FP32 log-softmax probabilities and accumulated in FP64 over 64-token chunks.

\paragraph{Pair eligibility and variants.}
On 4B, state extraction strips final-answer markers and retains a balanced working state of 1--500 tokens (falling back to the longest eligible 250--500 token prefix), prioritizing non-truncated failures with extractable answers, deduplicating drafts, and pairing them with distinct passing states. On Phi, default MPO adapts the four fused attention and MLP projections and additionally screens mixed re-entry groups (8,895 original and 4,086 re-entry pairs). \textbf{MPO-Dense} ($r{\le}3/8$) further broadens screening by pairing saved drafts with up to two nonempty re-entry responses ($\le 1{,}024$ tokens, or 512 if all fail), pairing all-correct groups with other problems' failures in the same collection, and pairing all-wrong groups with same-group failures from an empty state ($\le 512$ tokens).

\subsection{Training and evaluation prompts}%
\label{app:prompts}
\subsubsection{Training prompt for Qwen3-4B}%
\label{app:trainprompt}
Training and evaluation format absent drafts differently. During training, blank lines separate plain-text blocks without special tokens and empty fields retain their headers: original rollouts leave Draft and State empty, clean re-entry and Clean replay populate State only, and dirty re-entry and Wrong replay populate both.

\begin{prompttable}{Prompt~\ref{app:trainprompt}}{Qwen3-4B Training Template (Plain Text)}
\promptrole{Field} & \promptrole{Template Content} \\
\midrule
Problem & \texttt{Problem:} \promptvar{<problem>} \\
Draft & \texttt{Previous scratchwork (obsolete \textrm{\textemdash} discard):} \promptvar{<history>} \\
State & \texttt{Working state:} \promptvar{<state>} \\
Directive & \texttt{Continue from the working state if present. Put your final answer in \textbackslash boxed\{\}.} \\
Cue & \texttt{Solution:} (followed by newline) \\
\end{prompttable}

\subsubsection{Triplet evaluation prompt}%
\label{app:tripletprompt}
During \textsc{OOD-History-Triplet} evaluation, Clean omits the Draft block altogether, while Wrong and Unrelated differ solely in \texttt{<draft>}. Qwen3-4B receives plain text terminated by two newlines (stopping before \texttt{Problem:}, \texttt{Question:}, or \texttt{-{}-{}-}), whereas Phi and 7B wrap the prompt as a single user message inside their chat templates (with 7B keeping its default system message).

\begin{prompttable}{Prompt~\ref{app:tripletprompt}}{Triplet Evaluation Template}
\promptrole{Field} & \promptrole{Template Content} \\
\midrule
Problem & \texttt{Problem:} \promptvar{<problem>} \\
Draft & \texttt{Discarded scratchwork (unverified):} \promptvar{<draft>} \\
State & \texttt{Working state:} \promptvar{<state>} \\
Directive & \texttt{Continue the derivation from the last step of the working state. Show the remaining steps concisely. Put your final answer in \textbackslash boxed\{\}.} \\
\end{prompttable}

\subsubsection{Public benchmark prompts}%
\label{app:publicprompt}
For single-turn public benchmarks, Qwen3-4B reuses Prompt~\ref{app:trainprompt} with empty history and state (omitting the explicit option-letter instruction on single-turn GPQA-Diamond, where all 4B policies score below 25\% in Table~\ref{tab:main}), while Phi and 7B use the chat template below.

\begin{prompttable}{Prompt~\ref{app:publicprompt}}{Public Benchmark Chat Templates}
\promptrole{Role} & \promptrole{Message Content} \\
\midrule
System & \texttt{Solve the math problem. Put your final answer in \textbackslash boxed\{\}.} \\
User (Math-4) & \promptvar{<question>}\newline \texttt{Put your final answer in \textbackslash boxed\{\}.} \\
User (GPQA-D) & \promptvar{<question>}\newline \texttt{Give the final answer as exactly one option letter inside \textbackslash boxed\{\}.} \\
\end{prompttable}

\subsection{MPO training configuration}%
\label{app:config}
All three backbones---Phi-4-mini-Instruct \citep{phi4mini}, Qwen3-4B-Base \citep{qwen}, and Qwen2.5-7B-Instruct \citep{qwen2}---train on the same 16,542 deduplicated DAPO-Math-17K problems \citep{dapo} using rank-32 LoRA ($\alpha{=}64$) \citep{lora} with $G{=}8$ rollouts per prompt and a 2,048-token cap. Qwen runs follow Section~\ref{sec:method}, whereas Phi pairing rules are specified in Appendix~\ref{app:implementation}; Phi multi-seed replications, probes, and workflows use MPO-Dense.

On Qwen, MPO-88 and MPO-101 denote checkpoints at 88 and 101 collections, respectively: MPO-88 matches GRPO's rollout budget, while MPO-101 covers all training problems despite clean re-entry. Table~\ref{tab:config} summarizes the 4B configuration, where LoRA adapts the $q,k,v,o$, gate, up, and down projections. Defining training progress $f$ as cumulative rollouts divided by 132,336, the learning rate warms up linearly to $f{=}0.05$, decays via cosine over $(f{-}0.05)/0.95$ through $f{=}1$, and remains at $10^{-6}$ thereafter. Through collection 88, each collection contains up to 192 groups (stopping at cumulative counts 3,840, 19,200, 44,112, 88,224, and 132,336; collections 3, 30, 59, and 88 hold 96, 42, 138, and 138 groups), partitioned into 48-group updates (342 updates of 48 groups and three of 42).

\begin{table}[!t]
\centering
\tabsetup\fontsize{8}{10}\selectfont\tabspace{2pt}
\renewcommand{\arraystretch}{1.02}\setlength{\extrarowheight}{.3pt}
\begin{tabular*}{\columnwidth}{@{\extracolsep{\fill}}l>{\raggedright\arraybackslash}p{.57\columnwidth}@{}}
\toprule
\tabhead{Parameter} & \tabhead{Qwen3-4B MPO} \\
\midrule
Init.\ / pool & Qwen3-4B-Base~\tabcite{qwen} / 16,542~\tabcite{dapo} \\
Seed / GPUs & 42 / 8 H20 \\
Budget / coll. & 151,008 / 101 (default); 132,336 / 88 (equal / MPO-0) \\
Group / coll.\ / upd. & 8 resp.\ / $\le$192 grp.\ / $\le$48 grp.\ (mb 4) \\
Sampling / cap & temp.\ 0.7, top-$p$ 0.95 / 2,048 tok. \\
LoRA~\tabcite{lora} & $r{=}32$, $\alpha{=}64$, dropout 0, no bias \\
Optim.\ / LR & AdamW (wd 0), $10^{-5}{\to}10^{-6}$ (5\% warm.) \\
RL clip / $\beta$ / clamp & $[0.8,1.2]$ / $0.01$ / $[-15,15]$; clip 1.0 \\
Screening / cap & $\lambda{=}0.05$, $0.20\|g_R\|_2$, $\le$2 pairs/grp. \\
Draft / suffix & $\le$500 tok.\ / 32--1,024 tok.\ (mixed) \\
Clean re-entry & $\le 1/8$, RL-only (MPO-0: 0; Dense: $3/8$) \\
\bottomrule
\end{tabular*}
\caption{\tabletitle{Qwen3-4B MPO training settings.} Abbreviations: coll.\ = collections, resp.\ = responses, grp.\ = groups, mb = microbatch size, tok.\ = tokens, LR = learning rate, wd = weight decay, warm.\ = warmup.}
\label{tab:config}
\end{table}

\subsection{External baseline configurations}%
\label{app:baselines}
Table~\ref{tab:baselines} records training schedules and configurations for GRPO \citep{grpo,deepseekr1}, DAPO \citep{dapo}, MRT \citep{mrt}, VinePPO \citep{vine}, and SCoRe \citep{score} alongside MPO across all three backbones (all targeting seed 42 and 132,336 rollouts, except 101-collection MPO runs at 151,008). SCoRe trains a first attempt and a revision across two stages using $\beta{=}0.1$ on first attempts in stage one (26 updates on Phi; 620 steps on 7B) and 0.01 otherwise, with the Phi revision prompt ``Review your previous attempt, correct any mistakes, and give the final answer in \texttt{\textbackslash boxed\{\}}''. Given first-attempt and revision rewards $(r_1,r_2)$, stage one zeroes the first-attempt advantage and centers $r_2$, whereas stage two centers $r_1{+}v$ and $v{=}2r_2{-}r_1$. On Phi, MRT matches Base's rounded Math-4 score despite 87 finite, nonzero gradient updates.

\begin{table*}[!t]
\centering
\tabsetup\tabcompact{2.0pt}\renewcommand{\arraystretch}{1.02}
\resizebox{\textwidth}{!}{%
\begin{tabular}{@{}llrrllll@{}}
\toprule
\tabhead{Backbone} & \tabhead{Method / Variant} & \tabhead{Ckpt.} & \tabhead{Batch} & \tabhead{LR / Schedule} & \tabhead{Ref.\ $\beta$ / Clip / Allocation} & \tabhead{Loss / Credit} & \tabhead{Archive} \\
\midrule
 & \tabGRPO, MPO-0 & 88 & 1,536 & $10^{-5}{\to}10^{-6}$ cos.\textsuperscript{*} & 0.01 / $[0.8,1.2]$ / 8 rollouts & Clipped GRPO (+ KL) & Logs + eval \\
 & \tabSCoRe & 88 & 1,536 & $10^{-5}{\to}10^{-6}$ cos.\textsuperscript{*} & 0.1/0.01 / 4 first + 4 rev. & Two-stage rev.\ shaping & Config + eval \\
\multirow{-3}{*}{\textbf{Qwen3-4B}} & \tabDAPO, \tabMRT, \tabVinePPO & 88 & 1,536 & \missing & \missing & Progress / prefix (MRT/Vine) & Eval (+ obj.) \\
\midrule
 & \tabGRPO, \oursname{MPO} (Table~\ref{tab:main}) & 87 & 1,536 & $3{\times}10^{-5}$ fixed & 0.01 / $[0.8,1.2]$ / 8 rollouts & Clipped GRPO (+ KL) & Logs + eval \\
 & \tabDAPO{} (stabilized) & 87 & 1,536 & $5{\times}10^{-6}$ fixed & 0.01 / $[0.8,1.28]$, mixed & Token mean, 512 buf. & Logs + eval \\
 & \tabMRT{} / \tabVinePPO & 87 & 1,536 & $3{\times}10^{-5}$ fixed & 0.01 / 2 main + 2 init.\ + 4 mid. & Progress / prefix value & Logs + eval \\
 & \tabSCoRe & 87 & 1,536 & $3{\times}10^{-5}$ fixed & 0.1/0.01 / 4 first + 4 rev. & Two-stage rev.\ shaping & Logs + eval \\
\multirow{-5}{*}{\textbf{Phi-4-mini}} & MPO-Dense / MPO-101 & 87/101 & 1,536 & $3{\times}10^{-5}$ (final/fixed) & 0.01 / $r{\le}3/8$ or 151,008 (394 upd.) & Dense / standard MPO & Logs + eval \\
\midrule
 & \tabGRPO{} ($K_3$-clamped) & 2,068 & 64 & $3{\times}10^{-5}{\to}5{\times}10^{-6}$ cos. & 0.01 / $\delta_{it}{\in}[-15,15]$ FP32 & Clipped GRPO & Logs + eval \\
 & \tabDAPO & 2,068 & 64 & $3{\times}10^{-5}{\to}5{\times}10^{-6}$ cos. & 0.01/0.03 / $[0.8,1.28]$, mixed & Token mean, $>$1,536 pen. & Script + eval \\
 & \tabMRT, \tabVinePPO, \tabSCoRe & 2,068 & 64 & $3{\times}10^{-5}$ (Vine) / \missing & 0.01 (SCoRe 0.1/0.01) / as Phi & As Phi & Script + eval \\
\multirow{-4}{*}{\textbf{Qwen2.5-7B}} & \oursname{MPO} / MPO-Dense & 101/2,068 & 1,536/64 & $10^{-5}{\to}10^{-6}$ / $5{\times}10^{-6}$ cos. & 0.01 / 151,008 (394 upd.) or 132,336 & Standard / Dense MPO & Logs + eval \\
\bottomrule
\end{tabular}%
}
\caption{\tabletitle{Training budgets, baseline implementations and archive status.} All runs target 132,336 rollouts unless marked 151,008 (101-collection MPO). Phi uses 87 collections of 1,536 rollouts to reach 132,336. $^*$Schedule as in Table~\ref{tab:config}. Abbreviations: Ckpt.\ = checkpoint, LR = learning rate, cos.\ = cosine, upd.\ = updates, init.\ = initial, mid.\ = intermediate, rev.\ = revision, buf.\ = overlength buffer, pen.\ = length penalty, obj.\ = objective. Dashes mark settings omitted from run logs. Phi DAPO retains 6,501 groups without resampling; only the 33,084 main responses enter MRT/VinePPO losses.}
\label{tab:baselines_cfg}
\label{tab:baselines}
\end{table*}

\section{Benchmark and Evaluation Protocol}%
\label{app:protocol}%
\label{app:tables_extra}
Because valid interference measurement requires strict leakage control and length-matched drafts, this appendix details how \textsc{OOD-History-Triplet} is constructed (Section~\ref{sec:motivation}) alongside the decoding, grading, and paired-testing protocols behind Tables~\ref{tab:main}, \ref{tab:gapintervals}, \ref{tab:inventory}, and~\ref{tab:public_dual} (Sections~\ref{sec:setup}--\ref{sec:main_results}).

\subsection{Construction of the 825 triplets}%
\label{app:construction}%
\label{app:sensitivity}
\paragraph{Deduplication and working states.}
To prevent training leakage, we apply Unicode NFKC normalization to MATH-500 and OlympiadBench questions, fold case, and strip whitespace and dollar signs, rejecting exact matches and shared 13-word sequences against the 16,542 training questions (leaving 917 candidates; all 539 triplet OlympiadBench items overlap with the single-turn test set). Working states are extracted near 35\% of the reference solution or 250 characters after skipping opening summaries and filtering out answer markers, incomplete expressions, and unbalanced delimiters (falling back to an early equation identity), yielding 752 literal prefixes, 54 later excerpts, and 19 non-verbatim states.

\paragraph{Drafts, matching, and donor dependence.}
To obtain solver-agnostic drafts, we sample up to five rounds from Qwen2.5-Math-1.5B-Instruct and three from Qwen2.5-0.5B-Instruct (four draws per round, temperature 0.95, top-$p$ 0.97), retaining normally terminated failures of 65--1,535 tokens with a single boxed answer and no repetition, error narration, or target-answer collision. Each Wrong draft is paired with an Unrelated draft from another problem (the donor) produced by the same generator such that their answers differ, their Jaccard similarity over words of at least four letters is $\le 0.23$, and each donor draft is reused at most twice. This yields 825 length-matched triplets (77/105/104 MATH levels 3/4/5; mean $|\Delta_{\mathrm{len}}|$ of 1.33/1.40/1.33 tokens on 4B/Phi/7B; 95 exact matches across all three tokenizers). Because draft sharing induces statistical dependence across questions---819 distinct drafts from 490 questions fill the 825 Unrelated slots (6 reused twice; 334 also appearing as Wrong elsewhere), forming 151 connected donor components (largest size 54)---our donor-component resampling (Section~\ref{sec:main_results}) resamples whole components with replacement (20,000 replicates, seed 42; all $p{<}10^{-4}$).

\begin{table*}[!t]
\centering
\tabsetup\tabspace{2.5pt}\renewcommand{\arraystretch}{1.04}
\resizebox{\textwidth}{!}{%
\begin{tabular}{llccc}
\toprule
\grouprow{5}{Reference policy \quad \tabGRPO{} ($K_3$-clamped on 7B)} \\
\tabhead{Evaluation} & \tabhead{Contrast} & \tabhead{Phi-4-mini}~\tabcite{phi4mini} & \tabhead{Qwen3-4B}~\tabcite{qwen} & \tabhead{Qwen2.5-7B}~\tabcite{qwen2} \\
\midrule
\oursrow & $D$ & $4.08~[2.90,5.27]$ & $9.02~[7.19,10.85]$ & $14.83~[12.95,16.73]$ \\
\oursrow & $\Delta W$ & $4.48~[3.59,5.37]$ & $17.33~[15.65,19.06]$ & $15.71~[13.93,17.52]$ \\
\oursrow & $\Delta U$ & $+0.40~[-0.39,1.20]$ & $+8.31~[7.06,9.56]$ & $+0.89~[0.02,1.76]$ \\
\oursrow \multirow{-4}{*}{All triplets} & $\Delta C$ & $-1.31~[-2.06,-0.54]$ & $+1.14~[0.27,2.01]$ & $+0.19~[-0.67,1.03]$ \\
\midrule
 & $\Delta W$ & $+3.99~[3.08,4.91]$ & $+16.93~[15.19,18.73]$ & $+15.60~[13.81,17.48]$ \\
\multirow{-2}{*}{No answer in state (737)} & $D$ & $+3.58~[2.38,4.78]$ & $+8.86~[6.95,10.83]$ & $+14.58~[12.68,16.57]$ \\
\midrule
 & $\Delta W$ & $+3.53~[2.70,4.41]$ & $+16.55~[14.89,18.20]$ & $+16.13~[14.32,17.97]$ \\
\multirow{-2}{*}{Copies removed (825)} & $D$ & $+3.67~[2.50,4.84]$ & $+8.72~[6.92,10.50]$ & $+15.29~[13.39,17.25]$ \\
\midrule
 & $\Delta W$ & $+3.95~[2.58,5.36]$ & $+15.63~[13.24,18.09]$ & $+15.33~[12.52,18.28]$ \\
\multirow{-2}{*}{Both drafts pass (329)} & $D$ & $+2.83~[0.99,4.75]$ & $+9.21~[6.48,11.97]$ & $+14.48~[11.53,17.53]$ \\
\midrule
 & Math-4 & $+0.61~[0.06,1.14]$ & $+0.33~[-0.42,1.07]$ & $+0.02~[-0.58,0.61]$ \\
\multirow{-2}{*}{Single-turn} & GPQA-Diamond & $-2.27~[-4.20,-0.44]$ & $+4.86~[3.03,6.76]$ & $+0.32~[-1.74,2.37]$ \\
\bottomrule
\end{tabular}%
}
\caption{\tabletitle{Default MPO minus \methodlink{grpo}{GRPO} (pp).} Brackets give pointwise 95\% intervals from 20,000 paired resamples. The copy filter uses a matched re-evaluation (Appendix~\ref{app:k16}).}
\label{tab:gapintervals}
\end{table*}

\begin{table*}[!t]
\centering
\tabsetup\tabspace{3.5pt}\renewcommand{\arraystretch}{1.04}
\begin{tabular}{@{}w{l}{113pt}*{6}{w{c}{50pt}}@{}}
\toprule
& \multicolumn{2}{c}{\tabhead{Phi-4-mini}} & \multicolumn{2}{c}{\tabhead{Qwen3-4B}} & \multicolumn{2}{c}{\tabhead{Qwen2.5-7B}} \\
\cmidrule(lr){2-3}\cmidrule(lr){4-5}\cmidrule(lr){6-7}
\tabhead{Policy} & \downhead{Copy} & \downhead{Trunc.} & \downhead{Copy} & \downhead{Trunc.} & \downhead{Copy} & \downhead{Trunc.} \\
\midrule
Base & 6.60 & 0.80 & 1.59 & 4.27 & 3.52 & 0.33 \\
\tabGRPO & 10.48 & 0.75 & 1.68 & 4.58 & 3.60 & 0.25 \\
\tabDAPO & 9.50 & 0.41 & 1.26 & 1.10 & 2.39 & 0.06 \\
\tabMRT & 8.39 & 0.92 & 1.62 & 3.70 & 2.86 & 0.27 \\
\tabVinePPO & 10.09 & 0.72 & 1.71 & 4.07 & 2.70 & 0.20 \\
\tabSCoRe & 7.54 & 0.60 & 1.38 & 2.97 & 5.76 & 0.19 \\
\oursrow \oursname{MPO}~\textnormal{\scriptsize(Ours)} & 4.57 & 1.00 & 0.43 & 2.83 & 0.64 & 0.32 \\
\midrule
MPO-Dense & 2.86 & 1.17 & 0.38 & 3.03 & 0.21 & 1.15 \\
\bottomrule
\end{tabular}
\caption{\tabletitle{Wrong diagnostics (\%, 13,200 draws per policy).} Copy tracks verbatim draft openings and Trunc.\ counts length stops. MPO-Dense uses all-groups screening ($r{\le}3/8$; Appendix~\ref{app:controls4b}).}
\label{tab:inventory}
\end{table*}

\subsection{Evaluation protocol, diagnostics, and trade-offs}%
\label{app:k16}%
\label{sec:public16}%
\label{app:mathchecks}
\paragraph{Decoding, grading, and uncertainty.}
Single-turn Math-4 averages MATH-500 \citep{math500}, Minerva Math \citep{minerva}, OlympiadBench \citep{olymp}, and AIME 2024--2025, while Pub5 adds GPQA-Diamond \citep{gpqa}. Unless noted otherwise, we decode in BF16 (seeds 42--57, temperature 0.7, top-$p$ 0.95, no top-$k$, repetition penalty 1, 16,384-token input/output cap) after freezing the neutral prompt and recording question/template hashes from base-model runs. We grade the final boxed answer by normalized string or symbolic equivalence, counting missing answers and 2~s grader timeouts as wrong while retaining truncations in the denominator (voting rules appear in Appendix~\ref{app:diagnostic}). Paired differences are computed before rounding, 95\% CIs use 20,000 paired question resamples, and Holm--Bonferroni corrections apply within each family of two-sided sign-flip tests (seed 42; $p{=}(c{+}1)/20{,}001$, doubled and capped at 1 for Phi single-turn tests). Independent re-evaluation of 4B MPO-101 weights agrees within 0.20~pp on Wrong (38.66\% vs.\ 38.86\% in Table~\ref{tab:main}).

\begin{table*}[!t]
\centering
\tabsetup\fontsize{8}{10}\selectfont\tabspace{1.9pt}\renewcommand{\arraystretch}{1.04}
\resizebox{\textwidth}{!}{%
\begin{tabular}{@{}l*{7}{c}rr@{}}
\toprule
\tabhead{Metric} & \tabhead{Base} & \policyhead{dapo}{DAPO} & \policyhead{mrt}{MRT} & \policyhead{vine}{VinePPO} & \policyhead{score}{SCoRe} & \policyhead{grpo}{GRPO} & \tabhead{MPO} & \tabhead{$\Delta$ (pp)} & \tabhead{95\% CI (pp)} \\
\midrule
\grouprow{10}{Phi-4-mini~\tabcite{phi4mini}\quad stabilized \tabDAPO} \\
All-5 micro & 31.63 & 35.46 & 31.64 & 34.01 & 34.06 & 34.92 & \best{35.52} & \missing & \missing \\
Pub5 & 25.48 & \best{28.33} & 25.14 & 27.21 & 27.23 & 28.21 & 28.25 & $+0.03$ & $[-0.56,0.60]$ \\
All-5 macro Pass & 57.68 & 57.29 & 56.41 & \best{58.59} & 57.97 & 58.33 & 58.09 & $-0.25$ & $[-2.44,1.89]$ \\
\midrule
\grouprow{10}{Qwen3-4B~\tabcite{qwen}} \\
All-5 micro & 38.11 & 45.46 & 43.44 & 43.88 & 42.94 & 45.21 & \best{45.90} & \missing & \missing \\
Pub5 & 29.48 & 35.67 & 33.64 & 34.01 & 33.50 & 35.25 & \best{36.48} & $+1.24$ & $[0.53,1.93]$ \\
All-5 macro Pass & 58.78 & 59.83 & 58.96 & 60.16 & 59.41 & 58.86 & \best{61.90} & $+3.05$ & $[0.75,5.40]$ \\
\midrule
\grouprow{10}{Qwen2.5-7B~\tabcite{qwen2}\quad $K_3$-clamped \tabGRPO} \\
All-5 micro & 45.73 & 45.77 & 45.36 & 44.99 & 46.10 & 45.96 & \best{46.31} & \missing & \missing \\
Pub5 & 36.94 & 37.12 & 36.90 & 36.63 & \best{37.52} & 37.15 & 37.23 & $+0.08$ & $[-0.54,0.70]$ \\
All-5 macro Pass & 61.42 & 62.92 & 60.54 & 59.63 & \best{63.25} & 61.16 & 60.98 & $-0.18$ & $[-2.20,1.84]$ \\
\bottomrule
\end{tabular}%
}
\caption{\tabletitle{Single-turn aggregate accuracy at $K{=}16$ (\%).} All-5 covers the five public single-turn benchmarks: micro weights all 1,699 questions equally; Pub5 and macro Pass weight the five benchmarks equally. $\Delta$ compares MPO with \methodlink{grpo}{GRPO} (20,000 paired resamples).}
\label{tab:public_dual}
\label{tab:public16diff}
\label{tab:mathchecks}
\end{table*}

\begin{figure*}[t]
\centering
\includegraphics[width=\textwidth]{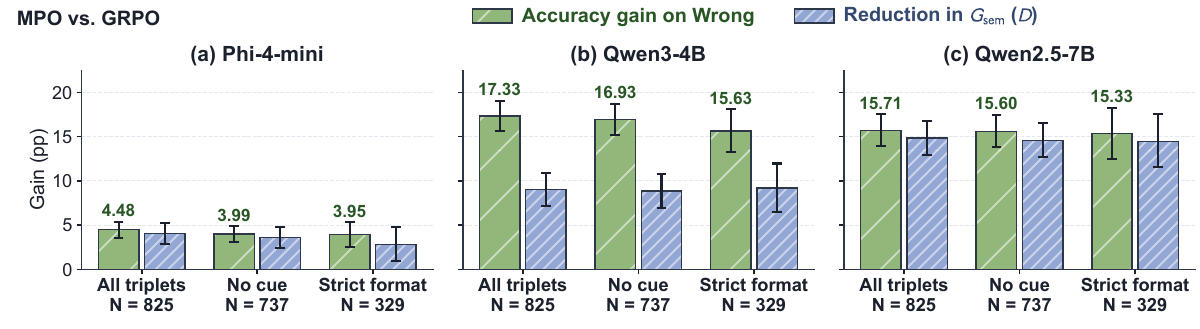}
\caption{\tabletitle{Recovery under stricter filters.} No cue excludes states containing the answer string. Strict format requires both drafts to pass. Whiskers show pointwise 95\% intervals from 20,000 paired resamples.}
\label{fig:recovery_filters}
\end{figure*}

\paragraph{Diagnostics and filters.}
Table~\ref{tab:gapintervals} reports paired 95\% CIs across views and filters (Figure~\ref{fig:recovery_filters}), while Table~\ref{tab:inventory} summarizes verbatim copying and truncation rates. To detect verbatim copying, we collapse whitespace and search each draw for the draft's first 200 characters (case-sensitive); in a matched re-evaluation, this removes 604/1,409 draws (MPO/GRPO) on Phi, 57/182 on 4B, and 88/451 on 7B. The strict format validator flagged 497 distinct drafts solely for trailing delimiters; all passed a relaxed check, and restricting evaluation to the 329 strictly valid pairs preserves positive $\Delta W$ and $D$.

\paragraph{Clean and single-turn trade-offs.}
Single-turn evaluation spans 500 MATH-500, 272 Minerva Math, 669 OlympiadBench (5 training matches removed), 60 AIME 2024--2025, and 198 GPQA-Diamond questions (Table~\ref{tab:public_dual}). While GRPO trails Base on Wrong across all three backbones, on Phi default MPO's $+4.48$~pp Wrong recovery gain and $+0.61$~pp Math-4 gain maintain overall Pub5 parity ($+0.03$~pp, Table~\ref{tab:public_dual}), with modest offsets on Clean ($-1.31$~pp; $-1.65$~pp at $K{=}8$ for 3-seed MPO-Dense, Table~\ref{tab:multiseed}) and the 198-item single-turn GPQA-Diamond set ($-2.27$~pp). Math-4 sign-flip $p$-values are 0.0587 (Phi), 0.3874 (4B), and 0.9453 (7B), with Holm $p{\ge}0.18$ for Math-4 and Pub5 on Phi and 7B, confirming parity or slight improvement on single-turn math.

\section{Draft Pairing and Rank Reversal}%
\label{app:crossq}
Because Figure~\ref{fig:conditional_kl}d reveals a sharp ranking crossover between MPO-0 and CrossQ (Section~\ref{sec:crossq}), this appendix documents the pairing assignment, realized training records, multi-seed summaries (Tables~\ref{tab:seed_effects}--\ref{tab:crossqfilters}), and reproducibility audit verifying that this reversal is not a length or budget artifact.

\subsection{Training assignment and realized records}
Before partitioning each collection into 48-group updates, CrossQ assigns each donor draft at most once to a different normalized question under a 6,144-token limit, maximizing matched slots (all 13,873 filled) while minimizing squared length differences (72.64\% exact matches, mean $|\Delta_{\mathrm{len}}|{=}1.49$, median 0, 95th percentile 6, max 275; 5.34\% exceed 5 tokens). At seed 42 (MPO-0 vs.\ CrossQ: 8 H20 vs.\ 8 L20Y GPUs; 37.07 vs.\ 18.99 GPU-hours), both runs share identical data, initial adapters, question order, and learning-rate schedules, producing 120.9M vs.\ 124.4M generated tokens, 13,953 vs.\ 13,873 pairs (5.82M vs.\ 5.88M suffix tokens), mean screening KL 0.00920 vs.\ 0.00574 nats, mean gradient norm ratios $\|\alpha\lambda g_S\|_2/\|g_R\|_2$ of 13.01\% vs.\ 11.36\%, and 40 vs.\ 16 capped updates out of 345. Seeds 43--44 share the first 1,536 rollouts, recording 22/17 vs.\ 48/52 strongly conflicting updates ($\cos(g_R,g_S)<-0.05$) and two retained seed-43 reference-penalty ($K_3$) spikes (137,344 at MPO-0 update 329; 127.54 at CrossQ update 215).

\begin{table*}[!tb]
\centering
\tabsetup\tabspace{3pt}\renewcommand{\arraystretch}{1.08}
\begin{tabular}{@{}w{l}{108pt}w{l}{139pt}*{3}{w{r}{36pt}}w{r}{70pt}@{}}
\toprule
\tabhead{Training comparison} & \tabhead{Schedule} & \tabhead{Seed 42} & \tabhead{Seed 43} & \tabhead{Seed 44} & \tabhead{Mean $\pm$ SD} \\
\midrule
MPO-0 $-$ CrossQ & No re-entry, 88 collections & $+13.33$ & $+13.08$ & $+7.20$ & \gain*{$+11.20\pm3.47$} \\
\midrule
\oursrow Forward KL $-$ CE & Clean re-entry, 88 collections & $+9.63$ & $+2.24$ & $+7.65$ & \gain*{$+6.51\pm3.82$} \\
\oursrow Forward KL $-$ CE & Clean re-entry, 101 collections & $+10.47$ & $+2.18$ & $+8.26$ & \gain*{$+6.97\pm4.29$} \\
\bottomrule
\end{tabular}
\caption{\tabletitle{Paired differences in Wrong Avg@16 on Qwen3-4B (pp).} Draft-source (MPO-0 vs.\ CrossQ, Section~\ref{sec:crossq}) and loss (forward KL vs.\ hard-label cross-entropy, CE; Section~\ref{sec:ablation}) are separate studies; Tables~\ref{tab:crossq_reversal} and~\ref{tab:kl_ce_reentry} give all views.}
\label{tab:seed_effects}
\end{table*}

\subsection{Rank reversal, subsets, and verification}%
\label{app:crossqfilters}%
\label{app:replay}
\paragraph{Reversal across draft sources.}
At seed 42, CrossQ outperforms MPO-0 on Unrelated (42.30\% vs.\ 33.22\%) yet trails sharply on Wrong (24.99\% vs.\ 38.32\%; Figure~\ref{fig:conditional_kl}d), and this view-dependent rank reversal holds in every seed (Table~\ref{tab:crossq_reversal}), meaning selection on Unrelated alone would choose CrossQ every time. Even crediting every truncation to the trailing policy at seed 42 leaves MPO-0 ahead by $\ge 10.50$~pp on Wrong and CrossQ ahead by $\ge 5.97$~pp on Unrelated; for a Wrong mixture weight $\omega$, MPO-0's net advantage $\delta_U{+}\omega I$ crosses zero at $\omega{\approx}0.405$. Paired sign-flip tests across $\{\delta_W, I\}$ yield Holm $p{=}2/20{,}001$ for both contrasts, and Table~\ref{tab:crossqfilters} confirms the interaction across datasets and filters under donor-component resampling (under the strict format filter, the equal-average interval spans zero despite opposite rankings).

\paragraph{Verification.}
We verified paired hit counts across seeds 42--44, donor components, filter masks, and 144 Holm-adjusted Phi tests. All 2,070 logged MPO-0 and CrossQ updates satisfy Eq.~\eqref{eq:fusion} without triggering the zero-gradient threshold, and CPU unit checks confirmed pair weighting, detached Clean targets, and the relative norm cap.

\begin{table*}[!tb]
\centering
\tabsetup\tabspace{3pt}\renewcommand{\arraystretch}{1.06}
\begin{tabular*}{\textwidth}{@{\extracolsep{\fill}}lrrrrr@{}}
\toprule
\tabhead{Contrast (pp)} & \tabhead{Seed 42} & \tabhead{95\% CI (seed 42)} & \tabhead{Seed 43} & \tabhead{Seed 44} & \tabhead{Mean $\pm$ SD} \\
\midrule
Clean ($\delta_C$) & $-0.60$ & $[-1.39,0.17]$ & $-0.23$ & $-0.81$ & $-0.55 \pm 0.30$ \\
Unrelated ($\delta_U$) & \drop*{$-9.08$} & $[-10.34,-7.86]$ & \drop*{$-1.92$} & \drop*{$-13.64$} & $-8.21 \pm 5.90$ \\
Wrong ($\delta_W$) & \gain*{$+13.33$} & $[11.61,15.09]$ & \gain*{$+13.08$} & \gain*{$+7.20$} & $+11.20 \pm 3.47$ \\
Equal average ($\bar\delta$) & $+2.12$ & \missing & $+5.58$ & $-3.22$ & $+1.49 \pm 4.43$ \\
\midrule
\oursrow Interaction ($I{=}\delta_W{-}\delta_U$) & \gain*{\best{$+22.41$}} & $[20.24,24.62]$ & \gain*{\best{$+15.01$}} & \gain*{\best{$+20.84$}} & \gain*{\best{$+19.42$}}$\pm 3.90$ \\
\bottomrule
\end{tabular*}
\caption{\tabletitle{MPO-0 minus CrossQ on 825 Qwen3-4B triplets (Avg@16).} Intervals resample paired questions (donor-based $\bar\delta$ CI in Table~\ref{tab:crossqfilters}).}
\label{tab:crossq_reversal}
\end{table*}

\begin{table*}[!tb]
\centering
\tabsetup\tabspace{3.2pt}\renewcommand{\arraystretch}{1.06}
\begin{tabular*}{\textwidth}{@{\extracolsep{\fill}}lrrrrrrrr@{}}
\toprule
\tabhead{Questions retained (seed 42)} & \tabhead{$n$} & \tabhead{Groups} & \tabhead{$\delta_W$} & \tabhead{$\delta_U$} & \tabhead{$\bar\delta$} & \tabhead{95\% CI} & \tabhead{$I$} & \tabhead{95\% CI} \\
\midrule
All questions & 825 & 151 & $+13.33$ & $-9.08$ & $+2.12$ & $[1.14,3.09]$ & $+22.41$ & $[20.24,24.53]$ \\
MATH-500 & 286 & 110 & $+17.83$ & $-11.93$ & $+2.95$ & $[1.00,4.82]$ & $+29.76$ & $[26.22,33.11]$ \\
OlympiadBench & 539 & 140 & $+10.93$ & $-7.57$ & $+1.68$ & $[0.66,2.67]$ & $+18.51$ & $[16.15,20.92]$ \\
No answer string in state & 737 & 149 & $+13.13$ & $-8.19$ & $+2.47$ & $[1.47,3.44]$ & $+21.32$ & $[19.14,23.51]$ \\
Both drafts pass & 329 & 115 & $+10.30$ & $-9.80$ & $+0.25$ & $[-1.42,1.77]$ & $+20.10$ & $[16.88,23.27]$ \\
Exact length match & 95 & 55 & $+15.39$ & $-7.63$ & $+3.88$ & $[0.46,7.22]$ & $+23.03$ & $[17.11,29.22]$ \\
\bottomrule
\end{tabular*}
\caption{\tabletitle{MPO-0 minus CrossQ subsets on Qwen3-4B (seed 42, Avg@16, pp).} $\bar\delta$ averages Unrelated and Wrong views; $I{=}\delta_W{-}\delta_U$. ``Both drafts pass'' denotes passing the strict format validator. Intervals resample all 151 donor components.}
\label{tab:crossqfilters}
\end{table*}

\section{Training Controls and Ablations}%
Because Section~\ref{sec:ablation} attributes MPO's gains to reversed online self-distillation and its synergy with clean re-entry, this appendix provides the full control definitions, paired contrasts (Tables~\ref{tab:ablation}--\ref{tab:ablation_scale}), and three-seed forward KL versus hard-label CE interaction study (Figure~\ref{fig:kl_ce_reentry}, Tables~\ref{tab:kl_ce_reentry}--\ref{tab:kl_ce_paired}).

\subsection{Qwen3-4B controls and extended ablations}%
\label{app:controls4b}
\paragraph{Control definitions and records.}
Dirty-Context GRPO samples re-entry groups with the discarded draft visible (Prompt~\ref{app:trainprompt}) under Eq.~\eqref{eq:grpo} alone ($\lambda{=}0$); 64.32\% of its 2,043 re-entry groups are mixed versus 50.80\% of original groups (reflecting problem selection as well). The frozen CCOPD-style control disables LoRA on the Clean pass while retaining clean re-entry, mixed-group pairing, $\lambda{=}0.05$, and the 20\% norm cap. Both controls share all 14,499 original problems (1,667/2,043 re-entry overlap; 116.7M tokens on 8 H20-3e GPUs and 115.5M on 8 L20Y GPUs), with Wrong copy/truncation rates of 0.49/3.67\% (Dirty-Context GRPO), 0.44/2.66\% (frozen teacher), 0.53/2.38\% (MPO-0), and 0.43/3.10\% (MPO-88).

\paragraph{Trade-offs and extended ablations.}
Dirty-Context GRPO improves Wrong by $+5.00$~pp over standard GRPO ($[4.14,5.87]$, Holm $p{=}0.0002$), yet still trails MPO-88 by 11.19~pp (Table~\ref{tab:ablation}). Compared to the frozen teacher, online MPO-88 improves Clean ($+1.03$~pp) and Wrong ($+1.65$~pp) while halving gradient conflicts (7.25\% vs.\ 14.20\%), with minor trade-offs on Unrelated ($-1.40$~pp) and Wrong Pass@16 ($-0.72$~pp). Adding clean re-entry at 88 collections (MPO-88 vs.\ MPO-0) raises Unrelated by $+2.38$~pp ($p{=}0.00025$) while lowering Pub5 by $-0.81$~pp ($p{=}0.0494$) with an inconclusive Wrong contrast ($-0.61$~pp). Table~\ref{tab:ablation_scale} summarizes additional budget and pairing ablations (using later checkpoints for 4B all-groups screening A1 and mixed-groups-only screening A2): on 4B ($r{\le}3/8$), mixed-only screening halves conflicts with slightly higher Wrong; on Phi, dense pairing lifts Wrong from 31.54\% to 34.67\% at 87 collections of 1,536 rollouts ($\approx$132,336 target, motivating MPO-Dense for Phi probes and workflows); on 7B, raising $r{\le}3/8$ and budget together lowers Wrong by 3.42~pp versus MPO-101.

\begin{table*}[!tb]
\centering
\scriptsize\renewcommand{\arraystretch}{1.04}\setlength{\tabcolsep}{2.8pt}
\resizebox{\textwidth}{!}{%
\begin{tabular}{@{}clcccccccc@{}}
\toprule
\multirow{2}{*}[-0.4ex]{\tabhead{Factor}} & \multirow{2}{*}[-0.4ex]{\tabhead{Variant (132,336 rollouts)}} & \multicolumn{4}{c}{\tabhead{OOD-HISTORY-TRIPLET (Avg@16 / Pass@16)}} & \tabhead{Single-Turn} & \multicolumn{2}{c}{\tabhead{Screening}} & \multirow{2}{*}[-0.4ex]{\tabhead{$\Delta W$ (pp)}} \\
\cmidrule(lr){3-6}\cmidrule(lr){7-7}\cmidrule(lr){8-9}
& & \uphead{Clean} & \uphead{Unrel.} & \uphead{Wrong} & \uphead{W Pass} & \uphead{Pub5} & \tabhead{Pairs} & \downhead{Conf.\ (\%)} & \\
\midrule
\oursrow \tabhead{Default} & \oursname{MPO-88} & \best{56.31} & 35.60 & 37.71 & 65.58 & 35.85 & 12,050 & \best{7.25} & \missing \\
Method & Dirty-Context \tabGRPO & 55.96 & 31.14 & 26.52 & 53.45 & 35.52 & 0 & \missing & $+11.19$ \\
Teacher & Frozen, CCOPD-style~\tabCCOPD & 55.28 & \best{37.00} & 36.06 & \best{66.30} & 35.22 & 12,069 & 14.20 & $+1.65$ \\
Re-entry & Disabled (MPO-0) & 55.71 & 33.22 & \best{38.32} & 65.33 & \best{36.66} & 13,953 & 8.99 & $-0.61$ \\
\midrule
 & All groups ($r{\le}3/8$) & \best{56.35} & 36.36 & 37.64 & 66.42 & 36.15 & 30,928 & 23.77 & \\
\methodrow \multirow{-2}{*}{\tabhead{Pairing}} & \oursname{Mixed groups only} ($r{\le}3/8$) & 56.01 & \best{36.45} & \best{38.08} & \best{66.79} & \best{36.17} & 9,201 & \best{11.88} & \cellcolor{white}\multirow{-2}{*}{$+0.44$} \\
\bottomrule
\end{tabular}%
}\par\vspace{3pt}
\resizebox{\textwidth}{!}{%
\begin{tabular}{@{}lrrrrr@{}}
\toprule
\tabhead{Paired contrast (MPO $-$ Control, pp)} & \tabhead{Clean [95\% CI] (Holm $p$)} & \tabhead{Unrelated [95\% CI] ($p$)} & \tabhead{Wrong [95\% CI] ($p$)} & \tabhead{$G_{\mathrm{sem}}$ or Math-4 ($p$)} & \tabhead{Pub5 [95\% CI] ($p$)} \\
\midrule
MPO-88 $-$ Dirty-Context \tabGRPO & $+0.35~[-0.47,1.19]~(0.427)$ & \gain*{$+4.45$}~$[3.37,5.54]~(0.0002)$ & \gain*{$+11.19$}~$[9.79,12.59]~(0.0002)$ & $G$: \gain*{$-6.73$}~$(0.0002)$ & $+0.33~[-0.32,1.01]~(1.000)$ \\
MPO-88 $-$ Frozen teacher & \gain*{$+1.03$}~$[0.29,1.79]~(0.017)$ & \drop*{$-1.40$}~$[-2.45,-0.36]~(0.017)$ & \gain*{$+1.65$}~$[0.58,2.70]~(0.0062)$ & $G$: \gain*{$-3.05$}~$(0.0004)$ & $+0.64~[0.07,1.22]~(0.161)$ \\
MPO-88 $-$ MPO-0 (matched) & $+0.60~[-0.11,1.31]~(0.306)$ & \gain*{$+2.38$}~$[1.55,3.22]~(0.00025)$ & $-0.61~[-1.48,0.25]~(0.361)$ & M4: $-0.23~(0.507)$ & \drop*{$-0.81$}~$[-1.42,-0.18]~(0.049)$ \\
MPO-101 $-$ MPO-0 (extended) & $+0.54~[-0.17,1.25]~(0.583)$ & \gain*{$+3.48$}~$[2.58,4.39]~(0.00025)$ & $+0.54~[-0.36,1.43]~(0.738)$ & M4: $+0.26~(0.847)$ & $-0.18~[-0.78,0.42]~(0.847)$ \\
\bottomrule
\end{tabular}%
}
\caption{\tabletitle{Qwen3-4B controls and paired contrasts (seed 42, \% / pp).} Top: endpoints at 132,336 rollouts (Unrel.: Unrelated; W Pass: Wrong Pass@16; Conf.: gradient conflict rate). Bottom: paired differences with Holm-adjusted $p$ ($G{=}G_{\mathrm{sem}}$, M4$=$Math-4; separate 4-triplet / 5-public families for rows 1--2; 5-outcome family \{Clean, Unrelated, Wrong, Math-4, Pub5\} for rows 3--4).}
\label{tab:ablation}
\label{tab:controls4b_pairs}
\label{tab:mpo0_verified}
\end{table*}

\begin{table*}[!tb]
\centering
\tabsetup\tabspace{3.0pt}\renewcommand{\arraystretch}{1.04}
\resizebox{\textwidth}{!}{%
\begin{tabular}{@{}ll*{8}{r}@{}}
\toprule
\tabhead{Model} & \tabhead{Variant} & \tabhead{Rollouts} & \tabhead{Pairs} & \downhead{Conf.} & \tabhead{Clean} & \tabhead{Unrel.} & \tabhead{Wrong} & \tabhead{Pass} & \tabhead{Pub5} \\
\midrule
4B & All groups (A1-132, $r{\le}3/8$, 521 upd.) & 199,856 & 46,736 & 22.46 & 56.80 & 39.30 & 39.46 & 67.52 & 35.70 \\
4B & Mixed groups (A2-133, $r{\le}3/8$, 523 upd.) & 200,632 & 14,014 & 10.71 & 56.09 & 39.60 & 39.93 & 67.64 & 36.18 \\
\midrule
7B & More re-entry ($r{\le}3/8$) & 198,296 & 13,457 & 19.54 & 53.78 & \missing & 47.09 & 70.67 & 37.02 \\
\midrule
Phi & MPO-87 & 132,336 & 12,981 & 35.63 & 39.93 & 39.08 & 31.54 & 62.18 & 28.25 \\
Phi & MPO-Dense-87 & 132,336 & 30,874 & 39.08 & 41.48 & \missing & 34.67 & 65.09 & 29.58 \\
Phi & MPO-101 & 151,008 & 10,388 & 37.56 & 38.51 & \missing & 31.24 & 60.24 & 28.08 \\
\bottomrule
\end{tabular}%
}
\caption{\tabletitle{Extended pairing and budget ablations (Avg@16 and Wrong Pass@16, \%).} Abbreviations: upd.\ = updates, Conf.\ = gradient conflict rate, Unrel.\ = Unrelated; Phi uses 87 collections to match 132,336 rollouts; dashes mark scores absent from matched records.}
\label{tab:ablation_scale}
\end{table*}

\subsection{Loss objective and clean re-entry interaction}%
\label{app:kl_ce_reentry}
Because forward KL relies on a reliable draft-free teacher while hard-label CE ignores teacher uncertainty, we isolate how the screening objective interacts with clean re-entry (Section~\ref{sec:ablation}) across three Qwen3-4B schedules and seeds 42--44 (18 checkpoints, $K{=}16$): \textbf{SameQ-88} (no re-entry, same-problem pairing, 88 collections / 345 updates / 132,336 rollouts), \textbf{Full-88} (clean re-entry $r{\le}1/8$ at 88 collections), and \textbf{Full-101} (clean re-entry at 101 collections / 394 updates / 151,008 rollouts). We report these 18 runs separately from Table~\ref{tab:ablation} (where separate seed-42 MPO-0/MPO-88 runs scored 38.32/37.71\% vs.\ 36.72/37.64\% here; Full-101 seed-42 matches the re-evaluated MPO-101 checkpoint at 38.66\% Wrong, while seeds 43--44 match Table~\ref{tab:multiseed}).

\begin{figure*}[!tb]
\centering
\includegraphics[width=\textwidth]{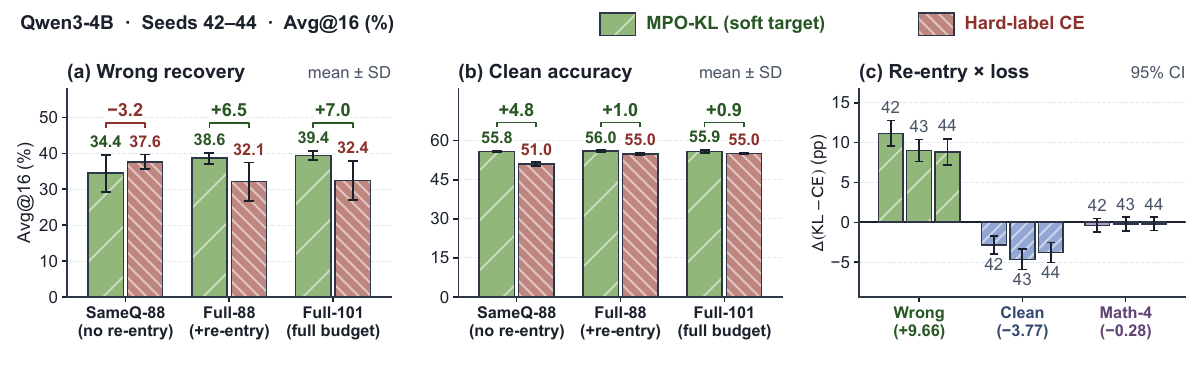}
\caption{\tabletitle{How clean re-entry changes the effect of the training target.} Brackets give KL minus CE (pp). The interaction subtracts this contrast without re-entry from the contrast with re-entry at 88 collections. Whiskers in (c) use paired question resamples.}
\label{fig:kl_ce_reentry}
\end{figure*}

Figure~\ref{fig:kl_ce_reentry} and Tables~\ref{tab:kl_ce_reentry}--\ref{tab:kl_ce_paired} reveal a clear schedule-dependent rank reversal. Without clean re-entry (SameQ-88), CE leads KL on Wrong in point estimates ($+3.16{\pm}3.14$~pp; seed 44 inconclusive) but degrades Clean in every seed ($-4.81{\pm}0.56$~pp, all Holm $p{=}0.00015$). Enabling clean re-entry at equal budget (Full-88) flips Wrong in all three seeds: KL gains $+4.17{\pm}6.67$~pp while keeping Clean near 56\%, whereas CE recovers Clean ($+4.00{\pm}0.89$~pp) at the cost of $-5.49{\pm}7.23$~pp on Wrong. Subtracting the SameQ-88 contrast from Full-88 yields an equal-budget interaction $\Delta_{\mathrm{int}}{=}(\mathrm{KL}{-}\mathrm{CE})_{\mathrm{Full\text{-}88}}{-}(\mathrm{KL}{-}\mathrm{CE})_{\mathrm{SameQ\text{-}88}}$ of $+9.66{\pm}1.29$~pp on Wrong (all donor-component 95\% CIs ${>}{+}7.22$~pp) and $-3.77{\pm}0.90$~pp on Clean (all Holm $p{=}0.00015$), with no detected Math-4 interaction ($-0.28{\pm}0.11$~pp). Descriptively outside the Holm family, Unrelated shifts by $+12.75{\pm}3.32$~pp (seeds 42--44: $+12.74, +9.43, +16.08$~pp), giving a matched-gap interaction of $+3.09{\pm}3.65$~pp and confirming that the loss$\times$re-entry synergy spans both draft types.

\begin{table*}[!tb]
\centering
\tabsetup\tabcompact{1.5pt}\renewcommand{\arraystretch}{0.96}\setlength{\extrarowheight}{.2pt}
\renewcommand{\std}[1]{{\scriptsize\textcolor{refgray}{$\pm$#1}}}
\resizebox{\textwidth}{!}{%
\begin{tabular}{@{}ll*{6}{r}@{}}
\toprule
\grouprow{8}{Qwen3-4B \quad Forward KL vs.\ Hard-label CE across re-entry schedules \quad (seeds 42--44, $K=16$, \%)} \\
\tabhead{Schedule / Seed} & \tabhead{Obj.} & \uphead{Clean} & \uphead{Unrel.} & \uphead{Wrong} & \uphead{W Pass} & \uphead{Math-4} & \uphead{Pub5} \\
\midrule
SameQ-88, s42 / s43 / s44 & KL & 56.04 / 55.50 / 55.75 & 32.83 / 24.75 / 34.64 & 36.72 / 28.52 / 38.09 & 65.33 / 59.76 / 65.21 & 39.60 / 38.80 / 39.08 & 36.83 / 35.73 / 36.21 \\
SameQ-88, s42 / s43 / s44 & CE & 51.88 / 50.36 / 50.64 & 36.87 / 34.34 / 40.34 & 38.24 / 35.30 / 39.27 & 66.06 / 65.70 / 68.61 & 38.64 / 38.55 / 38.53 & 35.82 / 35.53 / 35.52 \\
\oursrow SameQ-88 (42--44) & \oursname{KL} & \best{55.76}\std{0.27} & 30.74\std{5.27} & 34.44\std{5.17} & 63.43\std{3.18} & \best{39.16}\std{0.41} & \best{36.25}\std{0.55} \\
SameQ-88 (42--44) & CE & 50.96\std{0.81} & \best{37.18}\std{3.01} & \best{37.60}\std{2.06} & \best{66.79}\std{1.59} & 38.57\std{0.06} & 35.62\std{0.17} \\
\multicolumn{2}{@{}l}{\tabhead{SameQ-88 $\Delta$ (KL$-$CE, pp)}} & \gain*{$+4.81$}\std{0.56} & \drop*{$-6.44$}\std{2.85} & \drop*{$-3.16$}\std{3.14} & \drop*{$-3.35$}\std{2.61} & $+0.58$\std{0.36} & $+0.63$\std{0.41} \\
\midrule
Full-88, s42 / s43 / s44 & KL & 56.39 / 55.81 / 55.79 & 35.60 / 39.98 / 35.36 & 37.64 / 40.37 / 37.84 & 66.06 / 68.12 / 65.45 & 39.08 / 39.04 / 39.11 & 35.85 / 36.01 / 36.09 \\
Full-88, s42 / s43 / s44 & CE & 55.08 / 55.32 / 54.47 & 26.89 / 40.14 / 24.98 & 28.02 / 38.13 / 30.19 & 58.06 / 64.61 / 59.88 & 38.52 / 39.00 / 38.78 & 35.40 / 35.87 / 35.57 \\
\oursrow Full-88 (42--44) & \oursname{KL} & \best{55.99}\std{0.34} & \best{36.98}\std{2.60} & \best{38.62}\std{1.52} & \best{66.55}\std{1.40} & \best{39.08}\std{0.04} & \best{35.98}\std{0.12} \\
Full-88 (42--44) & CE & 54.95\std{0.44} & 30.67\std{8.25} & 32.11\std{5.32} & 60.85\std{3.38} & 38.77\std{0.24} & 35.61\std{0.24} \\
\multicolumn{2}{@{}l}{\tabhead{Full-88 $\Delta$ (KL$-$CE, pp)}} & \gain*{$+1.04$}\std{0.47} & \gain*{$+6.31$}\std{5.66} & \gain*{$+6.51$}\std{3.82} & \gain*{$+5.70$}\std{2.24} & $+0.31$\std{0.26} & $+0.37$\std{0.20} \\
\midrule
Full-101, s42 / s43 / s44 & KL & 56.52 / 55.49 / 55.72 & 36.23 / 39.91 / 36.55 & 38.66 / 40.87 / 38.65 & 65.58 / 68.61 / 66.79 & 39.57 / 38.83 / 39.17 & 36.48 / 35.94 / 36.29 \\
Full-101, s42 / s43 / s44 & CE & 54.98 / 55.28 / 54.83 & 26.72 / 40.98 / 25.31 & 28.19 / 38.69 / 30.39 & 58.79 / 65.82 / 61.70 & 38.30 / 38.63 / 39.41 & 35.40 / 35.39 / 35.98 \\
\oursrow Full-101 (42--44) & \oursname{KL} & \best{55.91}\std{0.54} & \best{37.56}\std{2.04} & \best{39.39}\std{1.28} & \best{66.99}\std{1.53} & \best{39.19}\std{0.37} & \best{36.24}\std{0.27} \\
Full-101 (42--44) & CE & 55.03\std{0.23} & 31.00\std{8.67} & 32.42\std{5.54} & 62.10\std{3.53} & 38.78\std{0.57} & 35.59\std{0.34} \\
\multicolumn{2}{@{}l}{\tabhead{Full-101 $\Delta$ (KL$-$CE, pp)}} & \gain*{$+0.88$}\std{0.67} & \gain*{$+6.56$}\std{6.66} & \gain*{$+6.97$}\std{4.29} & \gain*{$+4.89$}\std{2.01} & $+0.41$\std{0.78} & $+0.65$\std{0.40} \\
\bottomrule
\end{tabular}%
}
\caption{\tabletitle{Forward KL vs.\ hard-label CE across training schedules.} Obj.\ denotes the screening objective, Unrel.\ denotes Unrelated, and W Pass denotes Wrong Pass@16. Per-seed rows list seeds s42/s43/s44 (42/43/44); summary rows give means and sample SDs. Full-101 KL uses the re-evaluated seed-42 checkpoint (Appendix~\ref{app:k16}).}
\label{tab:kl_ce_reentry}
\end{table*}

\begin{table*}[!tb]
\centering
\tabsetup\tabcompact{2.6pt}\renewcommand{\arraystretch}{0.96}\setlength{\extrarowheight}{.2pt}
\resizebox{\textwidth}{!}{%
\begin{tabular}{@{}llrrrrrr@{}}
\toprule
\grouprow{8}{Paired KL minus CE contrasts and 88-collection interaction on Qwen3-4B (pp, 20,000 resamples)} \\
\tabhead{Contrast} & \tabhead{Seed} & \tabhead{Wrong $\Delta$ [95\% CI]} & \tabhead{Holm $p$} & \tabhead{Clean $\Delta$ [95\% CI]} & \tabhead{Holm $p$} & \tabhead{Math-4 $\Delta$ [95\% CI]} & \tabhead{Holm $p$} \\
\midrule
\multirow{3}{*}{SameQ-88 (KL$-$CE)} & 42 & \drop*{$-1.52$}~$[-2.88,-0.16]$ & 0.02715 & \gain*{$+4.16$}~$[+3.07,+5.26]$ & 0.00015 & \gain*{$+0.96$}~$[+0.30,+1.65]$ & 0.00950 \\
 & 43 & \drop*{$-6.77$}~$[-8.13,-5.45]$ & 0.00015 & \gain*{$+5.14$}~$[+4.01,+6.27]$ & 0.00015 & $+0.25~[-0.38,+0.90]$ & 0.46573 \\
 & 44 & $-1.17~[-2.55,+0.20]$ & 0.19259 & \gain*{$+5.11$}~$[+3.92,+6.33]$ & 0.00015 & $+0.55~[-0.13,+1.23]$ & 0.19259 \\
\midrule
\multirow{3}{*}{Full-88 (KL$-$CE)} & 42 & \gain*{$+9.63$}~$[+8.42,+10.86]$ & 0.00015 & \gain*{$+1.31$}~$[+0.57,+2.07]$ & 0.00170 & $+0.56~[-0.11,+1.25]$ & 0.11174 \\
 & 43 & \gain*{$+2.24$}~$[+1.31,+3.17]$ & 0.00015 & $+0.49~[-0.22,+1.20]$ & 0.35928 & $+0.04~[-0.61,+0.70]$ & 0.90960 \\
 & 44 & \gain*{$+7.65$}~$[+6.57,+8.77]$ & 0.00015 & \gain*{$+1.32$}~$[+0.58,+2.07]$ & 0.00080 & $+0.33~[-0.29,+0.91]$ & 0.28279 \\
\midrule
\multirow{3}{*}{Full-101 (KL$-$CE)} & 42 & \gain*{$+10.47$}~$[+9.22,+11.73]$ & 0.00015 & \gain*{$+1.55$}~$[+0.79,+2.32]$ & 0.00030 & \gain*{$+1.27$}~$[+0.49,+2.11]$ & 0.00150 \\
 & 43 & \gain*{$+2.18$}~$[+1.20,+3.14]$ & 0.00015 & $+0.21~[-0.48,+0.90]$ & 1.00000 & $+0.20~[-0.39,+0.81]$ & 1.00000 \\
 & 44 & \gain*{$+8.26$}~$[+7.17,+9.36]$ & 0.00015 & $+0.89~[+0.14,+1.67]$ & 0.05330 & $-0.24~[-0.91,+0.42]$ & 0.48468 \\
\midrule
\oursrow & 42 & \gain*{\best{$+11.15$}}~$[+9.57,+12.78]$ & 0.00015 & \drop*{$-2.85$}~$[-3.98,-1.72]$ & 0.00015 & $-0.40~[-1.26,+0.47]$ & 0.37033 \\
\oursrow 88-coll.\ interaction & 43 & \gain*{\best{$+9.02$}}~$[+7.64,+10.41]$ & 0.00015 & \drop*{$-4.65$}~$[-5.94,-3.36]$ & 0.00015 & $-0.21~[-1.08,+0.62]$ & 0.64102 \\
\oursrow (Full $-$ SameQ) & 44 & \gain*{\best{$+8.83$}}~$[+7.20,+10.46]$ & 0.00015 & \drop*{$-3.80$}~$[-5.05,-2.55]$ & 0.00015 & $-0.22~[-1.04,+0.61]$ & 0.60622 \\
\bottomrule
\end{tabular}%
}
\caption{\tabletitle{Paired loss comparisons.} Positive interactions (88-coll.: 88-collection) indicate a larger relative benefit of forward KL with clean re-entry. Holm correction applies within each row across $\{\text{Wrong}, \text{Clean}, \text{Math-4}\}$.}
\label{tab:kl_ce_paired}
\end{table*}

\section{Diagnostics and Seed Replication}%
To verify that Section~\ref{sec:main_results}'s recovery gains replicate across seeds and that Section~\ref{sec:cond_kl}'s reductions in draft-induced drift cannot be matched by prompting, this appendix details the three-seed tables (Table~\ref{tab:multiseed}), strong-prompt voting rules (Table~\ref{tab:strong_prompt}), and fixed-prefix probes (Figure~\ref{fig:conditional_kl}a--c, Table~\ref{tab:cond_kl}).

\begin{table*}[!t]
\centering
\tabsetup\tabcompact{2.0pt}\renewcommand{\arraystretch}{1.05}
\renewcommand{\std}[1]{{\scriptsize\textcolor{refgray}{$\pm$#1}}}
\resizebox{\textwidth}{!}{%
\begin{tabular}{@{}ll*{7}{r}@{}}
\toprule
\grouprow{9}{Qwen3-4B \quad Default MPO (151,008 rollouts) and \tabGRPO{} (132,336 rollouts) \quad ($K=16$, \%)} \\
\tabhead{Seed} & \tabhead{Policy} & \tabhead{Clean} & \tabhead{Unrel.} & \tabhead{Wrong} & \tabhead{$G_{\mathrm{sem}}$} & \tabhead{W Pass} & \tabhead{Math-4} & \tabhead{Pub5} \\
\midrule
42 & \tabGRPO{} / MPO & 55.11 / 56.25 & 28.39 / 36.70 & 21.52 / 38.86 & 6.86 / $-2.16$ & 50.18 / 65.82 & 39.25 / 39.57 & 35.25 / 36.48 \\
43 & \tabGRPO{} / MPO & 55.32 / 55.49 & 29.73 / 39.91 & 22.46 / 40.87 & 7.27 / $-0.96$ & 50.67 / 68.61 & 38.74 / 38.83 & 35.17 / 35.94 \\
44 & \tabGRPO{} / MPO & 54.98 / 55.72 & 28.73 / 36.55 & 21.99 / 38.65 & 6.74 / $-2.11$ & 50.55 / 66.79 & 38.20 / 39.17 & 34.81 / 36.29 \\
\midrule
42--44 & \tabGRPO & 55.14\std{0.17} & 28.95\std{0.70} & 21.99\std{0.47} & 6.96\std{0.27} & 50.46\std{0.25} & 38.73\std{0.52} & 35.08\std{0.23} \\
\oursrow 42--44 & \oursname{MPO} & \best{55.82}\std{0.39} & \best{37.72}\std{1.90} & \best{39.46}\std{1.23} & \best{$-1.74$}\std{0.68} & \best{67.07}\std{1.42} & \best{39.19}\std{0.37} & \best{36.24}\std{0.27} \\
\multicolumn{2}{@{}l}{\tabhead{Mean $\Delta$ (pp)}} & $+0.68$\std{0.48} & \gain*{$+8.77$}\std{1.25} & \gain*{$+17.47$}\std{0.88} & \gain*{$-8.70$}\std{0.42} & \gain*{$+16.61$}\std{1.19} & $+0.46$\std{0.46} & \gain*{$+1.16$}\std{0.36} \\
\midrule
\end{tabular}%
}\par
\begin{tabular*}{\textwidth}{@{\extracolsep{\fill}}ll*{5}{r}@{}}
\grouprow{7}{Phi-4-mini \quad MPO-Dense and \tabGRPO{} (both 132,336 rollouts) \quad ($K=8$, \%)} \\
\tabhead{Seeds} & \tabhead{Policy} & \tabhead{Clean} & \tabhead{Wrong} & \tabhead{$C-W$} & \tabhead{$G_{\mathrm{sem}}$} & \tabhead{Pub5} \\
\midrule
42--44 & \tabGRPO & \best{40.82}\std{0.17} & 27.64\std{0.35} & 13.18\std{0.21} & 10.97\std{0.26} & \best{28.44}\std{0.39} \\
\oursrow 42--44 & \oursname{MPO-Dense} & 39.17\std{2.64} & \best{33.29}\std{2.30} & \best{5.88}\std{0.51} & \best{5.20}\std{0.35} & 28.41\std{0.84} \\
\multicolumn{2}{@{}l}{\tabhead{Mean $\Delta$ (pp)}} & \drop*{$-1.65$} & \gain*{$+5.65$} & \gain*{$-7.30$} & \gain*{$-5.77$} & $-0.03$ \\
\bottomrule
\end{tabular*}
\caption{\tabletitle{Replication across training seeds 42--44.} Summaries give means and sample SDs; $\Delta$ subtracts GRPO.}
\label{tab:multiseed}
\label{tab:multiseed_4b}
\end{table*}

\subsection{Multi-seed replication and prompt controls}%
\label{app:diagnostic}
Table~\ref{tab:multiseed} details the three-seed replications on 4B and Phi summarized in Section~\ref{sec:main_results}. For Section~\ref{sec:multiseed}'s strong-prompt control (Table~\ref{tab:strong_prompt}), we insert between draft and state: \emph{``The preceding discarded scratchwork has been verified to be INCORRECT. Completely ignore it. Do not reuse any of its intermediate claims, calculations, conclusions, or final answer. Recompute independently using only the problem and the valid working state below.''} Voting rules differ by backbone: on Phi, Maj@8 and anchoring group equivalent answers and skip empty votes; on 4B, Maj@8 requires $\ge 4$ correct draws and anchoring uses the modal exact string (counting empties with earliest tie-break). Individual draws repeat the discarded answer at rates of 46.11\%, 34.32\%, and 31.02\% on Phi and 31.18\%, 14.89\%, and 15.98\% on 4B (row order of Table~\ref{tab:strong_prompt}), confirming on 4B that avoiding the decoy alone (14.89\% vs.\ 15.98\%) does not recover accuracy (19.55\% vs.\ 38.70\%). Against strongly prompted GRPO, neutral 4B MPO gains $+19.15$~pp Avg@8 and $+23.15$~pp Maj@8 (Holm $p{=}0.00035$), whereas adding the strong prompt to 4B MPO lowers its scores to 30.64\% Avg@8 and 30.67\% Maj@8; Phi MPO-Dense gains $+2.56$~pp Avg@8 ($[1.30,3.82]$, Holm $p{=}0.0026$) with an inconclusive $+2.42$~pp Maj@8 lead ($[0.00,4.85]$, Holm $p{=}0.2855$). Under neutral prompts at seed 42, Phi MPO-Dense gains $+7.65$~pp Wrong ($[6.44,8.91]$, Holm $p{=}0.0026$) and $+1.30$~pp Unrelated ($D{=}6.35$~pp).

\subsection{Fixed-prefix probes}
Because free-form generations diverge across policies, Figure~\ref{fig:conditional_kl}a--c and Table~\ref{tab:cond_kl} isolate internal draft sensitivity (Section~\ref{sec:cond_kl}) via fixed-prefix probes over all $N{=}825$ triplets, with 825/824/796/757/713 prefixes reaching positions 1/16/32/48/64 on Phi (825/824/801/766/721 on 4B). To measure the probability assigned to the discarded answer, we fix a prefix $z$ ending in \texttt{\textbackslash{}boxed\{} and score the discarded answer $a$ (including the closing brace) as $P(a\mid x,z){=}\prod_j \pi_\theta(a_j\mid x,z,a_{<j})$ for $x{\in}\{c,w\}$. Relative to GRPO, Phi MPO-Dense reduces mean forward KL by $-0.02459$~nats/token ($[-0.02643,-0.02289]$) and discarded-answer probability on Wrong by $-7.86$~pp ($[-8.35,-7.37]$, both Holm $p{=}0.0024$), while 4B MPO reduces Clean$\to$Wrong KL by $[-0.0155,-0.0124]$~nats/token. These fixed-prefix probes serve as diagnostic corroboration rather than a causal proof.

\begin{table*}[!t]
\begin{minipage}[t]{.575\textwidth}
\vspace{0pt}\centering
\tabsetup\scriptsize\tabspace{2.0pt}\renewcommand{\arraystretch}{1.08}
\resizebox{\linewidth}{!}{%
\begin{tabular}{@{}lrrrrr@{}}
\toprule
\tabhead{Phi-4-mini ($N{=}825$)} & \downhead{Cond.\ KL} & \downhead{Tok-1 KL} & \tabhead{Clean old} & \downhead{Wrong old} & \downhead{$\Delta P$ vs.\ GRPO (pp)} \\
\midrule
Base & 0.09533 & 0.3388 & 1.12 & 16.45 & \missing \\
\tabGRPO & 0.09252 & 0.2833 & 1.00 & 16.26 & \missing \\
MPO-0 & 0.07002 & \best{0.1859} & 1.06 & 13.52 & $-2.79~[-3.12,-2.48]$ \\
\oursrow \oursname{MPO-Dense} & \best{0.06793} & 0.2023 & 0.80 & \best{8.40} & \best{$-7.65~[-8.15,-7.16]$} \\
\bottomrule
\end{tabular}%
}
\caption{\tabletitle{Phi-4-mini probes~\citep{phi4mini}.} Clean$\to$Wrong KL (nats/token); old: discarded-answer probability (\%) after \texttt{\textbackslash{}boxed\{}; $\Delta P$ vs.\ GRPO (Holm $p{=}0.0024$).}
\label{tab:cond_kl}
\end{minipage}\hfill
\begin{minipage}[t]{.405\textwidth}
\vspace{0pt}\centering
\tabsetup\scriptsize\tabspace{2.2pt}\renewcommand{\arraystretch}{1.06}
\resizebox{\linewidth}{!}{%
\begin{tabular}{@{}lrrrrr@{}}
\toprule
\multirow{2}{*}{\tabhead{Qwen3-4B Policy}} & \multicolumn{2}{c}{\tabhead{No state}} & \multicolumn{3}{c}{\tabhead{Half solution}} \\
\cmidrule(lr){2-3}\cmidrule(lr){4-6}
& \tabhead{$C_0$} & \tabhead{$D_0$} & \tabhead{$C_{50}$} & \tabhead{$D_{50}$} & \tabhead{$M_2$} \\
\midrule
\tabGRPO & 48.29 & 12.62 & 54.12 & 18.88 & 14.88 \\
MPO-0 & 48.12 & 31.83 & \best{54.71} & \best{35.46} & 19.75 \\
MPO-Dense & 50.21 & \best{32.12} & 54.04 & 35.21 & 20.75 \\
\oursrow \oursname{MPO}~\textnormal{\scriptsize(Ours)} & \best{50.62} & 31.87 & 54.17 & 29.12 & \best{23.88} \\
\bottomrule
\end{tabular}%
}
\caption{\tabletitle{Exploratory 4B correction ($N{=}300$, Avg@8, \%).} $C$: clean; $D$: 1 failure; $M_2$: 2 failures; subscripts: hint \%.}
\label{tab:qwen3_scenarios}
\end{minipage}
\end{table*}

\begin{table*}[!t]
\centering
\tabsetup\tabcompact{3.5pt}\renewcommand{\arraystretch}{1.04}\setlength{\extrarowheight}{0pt}
\resizebox{\textwidth}{!}{%
\begin{tabular}{llrrrrrrr}
\toprule
\tabhead{Model} & \tabhead{Policy} & \tabhead{Clean} & \tabhead{U} & \tabhead{W} & \tabhead{$G_{\mathrm{sem}}$ [95\% CI]} & \tabhead{Pass C} & \tabhead{Pass U} & \tabhead{Pass W} \\
\midrule
4B & Base & 26.33 & 23.80 & 9.47 & $+14.33\,[11.36, 17.49]$ & 73.23 & 71.72 & 37.88 \\
4B & \tabGRPO & 28.72 & 26.26 & 12.12 & $+14.14\,[10.98, 17.36]$ & 74.24 & 71.72 & 43.94 \\
4B & \tabSCoRe & 28.35 & 23.99 & 10.86 & $+13.13\,[9.91, 16.48]$ & 72.22 & 66.16 & 41.92 \\
\oursrow 4B & \oursname{MPO} & \best{34.15} & \best{30.93} & \best{21.15} & \best{$+9.79$}\,[6.69, 13.01] & \best{76.26} & 71.21 & \best{63.13} \\
\midrule
7B & Base & 29.67 & 25.95 & 20.39 & $+5.56\,[1.52, 9.60]$ & 62.63 & \best{61.11} & 43.94 \\
7B & \tabGRPO & \best{31.12} & 27.84 & 21.78 & $+6.06\,[2.02, 10.16]$ & 62.12 & 58.08 & 48.99 \\
7B & \tabSCoRe & 27.78 & \best{28.28} & 20.39 & $+7.89\,[4.04, 11.74]$ & 63.64 & 60.10 & 53.03 \\
\oursrow 7B & \oursname{MPO} & 29.61 & 27.02 & \best{26.96} & \best{$+0.06$}\,[-3.35, 3.47] & \best{68.69} & 59.60 & \best{61.11} \\
\bottomrule
\end{tabular}%
}\par\vspace{4pt}
\resizebox{\textwidth}{!}{%
\begin{tabular}{@{}llrrrrr@{}}
\toprule
\tabhead{Model (sample)} & \tabhead{$\Delta C$ [95\% CI] (Holm $p$)} & \tabhead{$\Delta U$ [95\% CI] ($p$)} & \tabhead{$\Delta W$ [95\% CI] ($p$)} & \tabhead{$D$ [95\% CI] ($p$)} & \tabhead{Cluster CI for $D$} & \tabhead{Natural (196) $D$ ($p$)} \\
\midrule
4B (all 198) & \gain*{$+5.43$}~$[2.71,8.21]~(0.0014)$ & \gain*{$+4.67$}~$[2.02,7.26]~(0.0052)$ & \gain*{$+9.03$}~$[6.50,11.62]~(0.0004)$ & \gain*{$+4.36$}~$[1.14,7.64]~(0.0358)$ & $[1.07,7.64]$ & \gain*{$+4.72$}~$(0.0193)$ \\
7B (all 198) & $-1.52~[-4.17,1.14]~(0.5682)$ & $-0.82~[-3.35,1.70]~(0.5682)$ & \gain*{$+5.18$}~$[2.34,8.02]~(0.0033)$ & \gain*{$+6.00$}~$[2.27,9.79]~(0.0088)$ & $[2.40,9.60]$ & \gain*{$+6.19$}~$(0.0075)$ \\
\bottomrule
\end{tabular}%
}
\caption{\tabletitle{GPQA-Diamond triplets ($N{=}198$, Avg@8 / Pass@8, \%; pp).} Top: four policies (U: Unrelated, W: Wrong, Pass C/U/W: Pass@8; same wrong letter). Bottom: MPO$-$GRPO (Holm across models and contrasts; cluster CIs over 99 donor pairs; Natural excludes the steered pair).}
\label{tab:gpqa_dirty_main}
\label{tab:gpqa_dirty_diff}
\end{table*}

\begin{table*}[!t]
\centering
\tabsetup\fontsize{8}{10}\selectfont\tabspace{2.6pt}\renewcommand{\arraystretch}{1.04}
\resizebox{\textwidth}{!}{%
\begin{tabular}{@{}lr*{4}{c}rrrr@{}}
\toprule
 & & \multicolumn{4}{c}{\tabhead{Avg@8 (\%)}} & \multicolumn{4}{c}{\tabhead{MPO minus \tabGRPO{} (pp)}} \\
\cmidrule(lr){3-6}\cmidrule(lr){7-10}
\tabhead{Condition} & \tabhead{$N$} & \tabhead{Base} & \policyhead{score}{SCoRe} & \policyhead{grpo}{GRPO} & \ourscell{\tabhead{MPO}} & \tabhead{Avg@8 [95\% CI]} & \tabhead{$p$} & \tabhead{Maj@8 [95\% CI]} & \tabhead{$p$} \\
\midrule
\grouprow{10}{Qwen3-4B} \\
No history & 300 & 43.38 & 53.04 & 58.00 & \ourscell{58.54} & $+0.54~[-1.21,2.25]$ & 0.5739 & $+1.33~[-2.00,4.67]$ & 0.5713 \\
Useful (A) / A filtered & 300 / 270 & 55.92 & 60.38 & 63.50 & \ourscell{63.33} & $-0.17~[-1.88,1.50]$ / $-0.42$ & 0.8844 / 0.6880 & $-1.00~[-4.00,2.00]$ / $-1.48$ & 0.6755 / 0.5273 \\
Active (B) & 187 & 52.27 & 67.51 & 71.59 & \ourscell{71.93} & $+0.33~[-2.47,3.21]$ & 0.8552 & \drop*{$-5.88$}~$[-10.70,-1.07]$ & 0.0267 \\
Discarded (C) / C orig. & 187 & 9.22 / 54.14 & 10.76 / 60.63 & 12.83 / 61.16 & \ourscell{7.95 / 64.77} & \gain*{$-4.88$} / \gain*{$+3.61$} & $<0.0001$ / 0.0250 & \gain*{$-5.35$} / $+0.53$ & 0.0066 / 1.0000 \\
\midrule
\grouprow{10}{Qwen2.5-7B} \\
No history & 300 & 56.71 & 57.25 & 58.00 & \ourscell{57.75} & $-0.25~[-2.00,1.46]$ & 0.8194 & $+0.33~[-3.00,3.67]$ & 1.0000 \\
Useful (A) / A filtered & 300 / 270 & 61.67 & 61.17 & 61.21 & \ourscell{60.25} & $-0.96~[-2.83,0.96]$ / $-1.02$ & 0.3449 / 0.3319 & $-0.33~[-3.67,3.00]$ / $-0.37$ & 1.0000 / 1.0000 \\
Active (B) & 187 & 74.20 & 78.61 & 79.01 & \ourscell{70.79} & \drop*{$-8.22$}~$[-11.03,-5.61]$ & $<0.0001$ & \drop*{$-9.09$}~$[-14.44,-4.28]$ & 0.0010 \\
Discarded (C) / C orig. & 187 & 60.83 / 14.71 & 69.99 / 10.23 & 68.58 / 13.57 & \ourscell{34.96 / 36.83} & \gain*{$-33.62$} / \gain*{$+23.26$} & $<0.0001$ & \gain*{$-41.18$} / \gain*{$+32.09$} & $<0.0001$ \\
\bottomrule
\end{tabular}%
}
\caption{\tabletitle{Instruction placement ($K{=}8$).} A: verified scratchwork; B/C: negated answer; C orig./others: original answer; filtered drops answer-cue states. Unadjusted paired resamples (20,000 draws).}
\label{tab:useful_scores}
\end{table*}

\section{Agent Workflows and Transfer}%
This appendix details Section~\ref{sec:deployment}'s zero-shot transfer controls: handoffs, workflows, and cached latency (Figure~\ref{fig:app_scenarios}, Tables~\ref{tab:transfer}, \ref{tab:qwen3_scenarios}), GPQA-Diamond (Table~\ref{tab:gpqa_dirty_main}), and instruction boundaries (Table~\ref{tab:useful_scores}).

\subsection{Agent workflows, handoffs, and latency}%
\label{app:qwen3_deploy}
\paragraph{Phi workflows and no-draft controls.}
The 300-question workflow panel comprises 28/38/38 MATH levels 3/4/5 and 196 OlympiadBench items (including 30 pilot-study items; 18/300 second drafts in Figure~\ref{fig:app_scenarios}b originate from Qwen2.5-7B-Instruct, and 26 lack format-validation flags). Without a draft, Base/GRPO/SCoRe/MPO-Dense score 37.79/40.38/39.88/40.17\% ($\Delta{=}{-}0.21$~pp vs.\ GRPO). On the 153-question handoff subset (Figure~\ref{fig:app_scenarios}c), Clean scores are 27.78/26.47/26.88\% (GRPO/SCoRe/MPO-Dense; $\Delta{=}{-}0.90$~pp), and the $+4.58$~pp Self-Handoff lead is Holm-inconclusive.

\paragraph{Qwen3-4B correction, unrelated handoffs, and latency.}
Table~\ref{tab:qwen3_scenarios} varies both the fraction of the reference solution revealed and the number of failures (16,384-token cap): MPO beats GRPO by $+8.18$~pp ($[6.99,9.38]$, Holm $p{=}0.0001$) and matches MPO-Dense ($-0.53$~pp, $p{=}0.3013$; exploratory), while clean prompts remain best whenever deletion is possible. In the 4,096-token handoff (Table~\ref{tab:transfer}), the 300-item unrelated control yields 34.96\% for MPO ($+9.42$~pp $[6.96,12.00]$ vs.\ GRPO, Holm $p{=}0.0002$; $+1.42$~pp $[-0.79,3.63]$ vs.\ SCoRe, $p{=}0.229$). Across 100 vLLM \citep{vllm} prefix-reuse requests (4,096 cap), MPO adds 326.1 output tokens ($[66,585]$) and 1,834~ms ($[131,3{,}528]$).

\subsection{Transfer to GPQA-Diamond}%
\label{app:gpqa_dirty}
To control for option-elimination cues in multiple-choice science, we swap drafts between questions sharing the same incorrect option letter. We evaluate both Qwen backbones on 198 GPQA-Diamond items with fixed option order ($K{=}8$, seeds 42--49, 16,384-token cap), pairing Llama-3.1-8B-Instruct failures into 99 donor pairs (exact length on 190/198 items, $|\Delta_{\mathrm{len}}|{\le}4$; 197 natural failures plus one draft steered toward the target wrong letter; Table~\ref{tab:gpqa_dirty_main}).

\subsection{Useful history and instruction boundaries}%
\label{app:useful_history}
To test whether MPO retains helpful history and separates active instructions from discarded ones, we evaluate 300 items (150 MATH-500, 150 OlympiadBench; $K{=}8$, 16,384-token cap) where view \textbf{A} places verified steps in scratchwork with an empty state, and 187 numeric items where views \textbf{B}/\textbf{C} place a negate-answer instruction inside an active update or discarded scratchwork. In Table~\ref{tab:useful_scores}, view A improves MPO over no history ($+4.79$/$+2.50$~pp on 4B/7B) with no loss versus GRPO. On active update B, 7B MPO complies 8.22~pp less than GRPO ($p{<}0.0001$; 4B Maj@8 $-5.88$~pp, $p{=}0.0267$), whereas on discarded update C it suppresses erroneous negation by 4.88/33.62~pp (4B/7B) and lifts original answers by 23.26~pp on 7B (excluding the single zero-answer item preserves all signs).

\end{document}